\documentclass[10pt,twocolumn,letterpaper]{article}
\usepackage[pagenumbers]{cvpr}
\usepackage{multirow}
\usepackage{array}
\usepackage{bm}
\usepackage{enumitem}
\usepackage{colortbl}
\usepackage{pifont}
\usepackage{placeins}
\usepackage{dblfloatfix}

\newcommand{\cmark}{\ding{51}}
\newcommand{\xmark}{\ding{55}}
\definecolor{best}{RGB}{150,196,209}
\definecolor{second}{RGB}{216,235,240}
\newcommand{\pmstd}[1]{{\scriptsize$\pm$#1}}
\usepackage{xspace}
\newcommand{\method}{RoomActor\xspace}
\definecolor{cvprblue}{rgb}{0.21,0.49,0.74}
\usepackage[pagebackref,breaklinks,colorlinks,allcolors=cvprblue]{hyperref}
\usepackage[capitalize]{cleveref}
\crefname{section}{Sec.}{Secs.}
\crefname{table}{Tab.}{Tabs.}
\crefname{figure}{Fig.}{Figs.}
\crefname{equation}{Eq.}{Eqs.}
\def\confName{CVPR}
\def\confYear{2027}
\graphicspath{{fig/}}

\title{RoomActor: Metric Human Motion\\from a Single Photograph and a Sentence}
\author{Jingong Chen\textsuperscript{1} \quad
Sanghyeon Jun\textsuperscript{1} \quad
Yunhao Cheng\textsuperscript{1}\\
Vikas Dhiman\textsuperscript{2} \quad
Peiyu Li\textsuperscript{1} \quad
Kwanghee Won\textsuperscript{1*}\\[6pt]
{\small \textsuperscript{1}South Dakota State University \quad \textsuperscript{2}University of Maine System \quad \textsuperscript{*}Corresponding author}}

\begin{document}
\makeatletter
\twocolumn[%
  \@maketitle
  \begin{center}
  {\includegraphics[width=\textwidth]{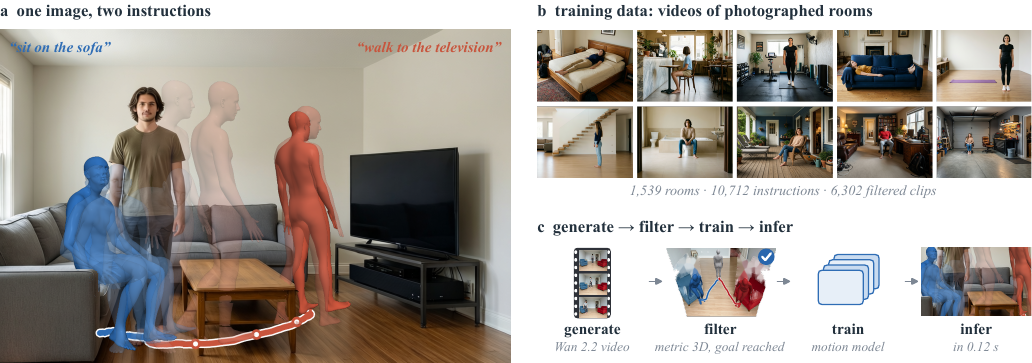}}
  \vspace{-2em}
  \captionof{figure}{\textbf{Metric human motion from one photograph and a sentence.} (a) In a held-out room, two instructions, one without a recorded motion, give two motions in the photograph's metric frame; motion starts from the photographed person, earlier frames fade, and a dot marks every $0.5$\,m of pelvis path. Our grounding network places each target; none is set manually. (b) The data engine animates photographs of $1{,}539$ rooms (examples shown) instead of using motion capture. (c) Generate: the video generator animates each instruction. Filter: a clip is kept only if its goal is reached in metric 3D. Train: the motion model learns from the kept clips. Infer: $0.12$\,s per motion.}
  \label{fig::teaser}
  \end{center}
]
\makeatother

\begin{abstract}
Scene-aware motion models learn to generate instruction-following human motion from motion capture paired with a limited number of scanned rooms, typically require a room scan at test time, and generalize poorly beyond their training environments.
Video generators are trained on far more diverse indoor scenes and can animate a person in a single photograph, but their outputs lack explicit metric 3D geometry, and many do not follow the instruction.
We present \textbf{\method}, a motion model that generates instruction-following human motion in a room from a single photograph without motion-capture training.
Our key observation is that a video generator can provide training supervision once its clips are reconstructed in metric 3D and verified against their instructions.
A \textit{counterfactual data engine} prompts the same photograph with multiple instructions, recovers the human motion and scene geometry of each clip in a common metric frame, and retains only clips that reach their goals. Using these verified clips, we train a \textit{scene-aware motion model} that represents the scene as a height map and the target as a region.
From a single view of real ScanNet scans, \method achieves a $75\%$ zero-shot success rate in $0.12$\,s per motion ($68\%$ with depth estimated from RGB alone).
On the official HUMANISE test scenes, it performs comparably to two scan-based methods trained on motion-capture data from the benchmark ($74\%$ versus $70\%$ and $75\%$). When restricted to the same single view, these methods drop below $68\%$, and their success rates fall to at most $13\%$ in rooms outside ScanNet, where \method achieves $40$ to $61\%$.
These results demonstrate that verified video-generated motion can serve as an alternative to motion capture for training scene-aware motion models, with stronger generalization to unseen environments.
Project page: \mbox{\url{https://jingong-chen.github.io/RoomActor/}}
\end{abstract}

\vspace{-1em}
\section{Introduction}
\label{sec::intro}

\begin{figure*}[t]
\centering
\includegraphics[width=\textwidth]{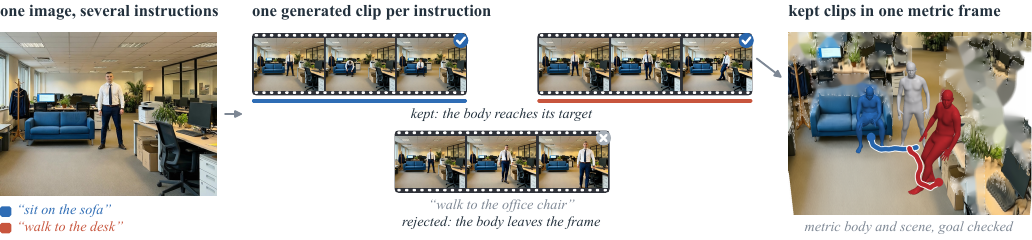}
\vspace{-2em}
\caption{\textbf{A video generator is not yet a source of motion data.} Prompted with several instructions on one photograph, a video generator returns one clip per instruction, but many clips cannot be used (actual outputs of our engine for this photograph). Not every failure shows in the pixels: our engine recovers the body and the scene of every clip in one metric frame and keeps a clip only when its goal is reached.}
\label{fig::motivation}
\vspace{-1.5em}
\end{figure*}
\begin{figure*}[t]
\centering
\includegraphics[width=\textwidth]{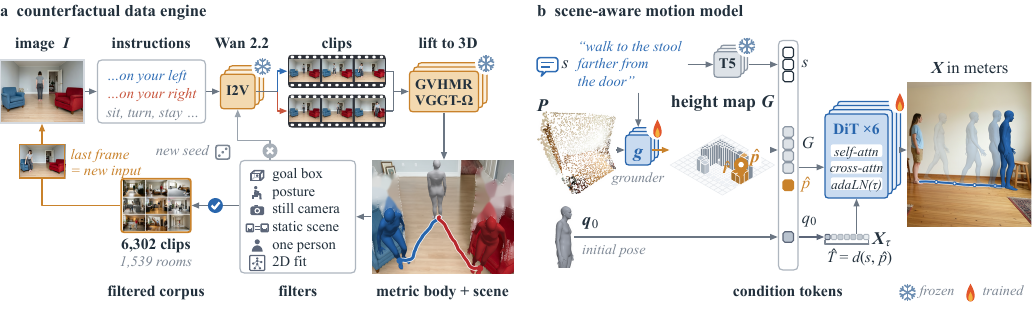}
\vspace{-2em}
\caption{\textbf{Counterfactual data engine and scene-aware motion model.} (a) The data engine prompts Wan~2.2 with an instruction set for one photograph $\bm{I}$, lifts each clip to metric 3D (GVHMR for the body, VGGT-$\Omega$ for the scene) and keeps it only if all six filters pass; a failed instruction is regenerated with a new seed, and the last frame of a kept clip (left) is the input image of a new one. All images are real outputs of the engine. (b) The motion model encodes the sentence $s$ with a frozen T5, the scene as a two-scale height map $\bm{G}$ of the cloud $\bm{P}$ with the grounder's target region $\hat{\bm{r}}$ as one channel (amber) and its point $\hat{\bm{p}}$, and the initial pose $\bm{q}_0$ as condition tokens. A DiT attends to them by cross-attention and denoises $\hat T=d(s,\hat{\bm{p}})$ frames, frame~$0$ fixed to $\bm{q}_0$, into the metric-scale motion $\bm{X}$.}
\label{fig::overview}
\vspace{-1.5em}
\end{figure*}
Scene-aware human motion generation aims to synthesize human actions that follow text instructions while respecting the surrounding environment.
For example, ``sit on the chair'' may require approaching the intended chair, avoiding obstacles, and assuming a physically plausible seated pose. This capability is particularly relevant to augmented reality (AR), where virtual humans can interact with a user's real-world environment rather than a predefined virtual scene~\cite{shi2025caring}.
Such interactions require physically grounded motion responsive to user instructions.

Generating such motion requires scene geometry and diverse examples of human-scene interaction (HSI). Text-to-motion models trained on motion capture~\cite{guo2022humanml3d,tevet2023mdm,zhang2023t2mgpt,guo2024momask} produce realistic motions from language but do not consider scene geometry. Scene-aware methods~\cite{wang2022humanise,huang2023scenediffuser,wang2024affordmotion,jiang2024trumans,jiang2024lingo,yi2024tesmo} incorporate 3D geometry but rely on motion capture paired with a limited set of scenes. Scaling such paired data requires labor-intensive motion capture and the preparation of diverse rooms, objects, and interaction layouts, restricting generalization to unseen environments. For example, Afford-Motion~\cite{wang2024affordmotion} and Cen et al.~\cite{cen2024text_scene} lose 55--63 percentage points in rooms outside ScanNet compared with their single-view ScanNet results (\cref{tab::afford}). Video generators~\cite{blattmann2023svd, wan2025} offer diverse HSI examples, but their outputs lack explicit metric 3D geometry and may violate instructions (\cref{fig::motivation}). Moreover, generating and recovering motion from a video per instruction is computationally expensive, limiting interactive applications~\cite{kim2025targetaware, li2024zerohsi, fantasyhsi, world2motion}.

Our key idea is to transfer the scene-dependent motion patterns learned by a video generator to a lightweight model through verified training data, rather than generating and recovering videos at inference. To obtain reliable examples, we recover human motion and scene geometry in a common metric 3D frame, enabling geometric verification of target locations and final posture.
Specifically, GVHMR~\cite{shen2024gvhmr} recovers world-grounded body motion, while VGGT-$\Omega$~\cite{wang2026vggtomega} reconstructs the background scene using the clip's camera intrinsics, with the scene scale anchored to the recovered body.
We then retain clips that pass goal-based checks and regenerate or reject failures.
Prompting the same photograph with different instructions generates counterfactual motion examples from a shared scene and initial pose.
These examples encourage the model to learn instruction-dependent motions rather than relying solely on scene-specific correlations.

We present \method, a scene-aware motion model trained on these verified video-generated clips (\cref{fig::teaser}).
Its data engine prompts Wan 2.2~\cite{wan2025} with several instructions per photograph, recovers human motion and scene geometry in metric 3D, and retains clips that pass automatic goal-based filters. At inference, scene geometry can be reconstructed from RGB using a 3D foundation model or obtained from measured depth.
\method represents the scene as a two-scale height map and the grounded target as a region, then uses a flow-matching transformer~\cite{lipman2023flowmatching, peebles2023dit} to generate metric motion from the observed initial pose.
Video synthesis is not needed at inference: the pipeline takes approximately 122 ms per motion on an RTX PRO 5000 GPU, reducing per-request computation relative to video generation.

On real ScanNet scans~\cite{dai2017scannet, wang2022humanise}, \method achieves $74.9\%$ zero-shot success with scan-derived depth, versus $66.7\%$ without the target region, and $67.9\%$ with RGB-estimated geometry.
On the official HUMANISE test scenes, it reaches $74.4\%$, compared with $69.8\%$ for Afford-Motion~\cite{wang2024affordmotion} and $74.9\%$ for Cen et al.~\cite{cen2024text_scene}, which use scanned geometry and motion-capture training data.
With a single view, these methods reach $67.0\%$ and $67.5\%$, respectively. In our held-out rooms and HM3D houses, their success rates drop to at most $12.9\%$, whereas \method achieves $60.8\%$ and $39.5\%$, respectively (\cref{tab::afford}). Controlled training further supports the stronger out-of-domain generalization of our video-generated training data (\cref{tab::capture}).

\noindent
Our contributions are threefold:
\begin{itemize}[leftmargin=*]
\itemsep2pt
\item \method, a lightweight scene-aware model that distills video-generated human-scene motion into efficient, text-instructed metric 3D motion through verified training examples.
It uses the initial pose, a two-scale scene height map, and a grounded target region; noisy target points encourage the model to use the region when an action starts on its target.

\item A counterfactual data engine that generates motions for several instructions from the same photograph and initial pose.
It recovers the body and scene in metric 3D and filters or regenerates clips using goal and consistency checks, providing supervision without environment-specific mocap. Models trained on these data generalize better outside ScanNet than those trained on HUMANISE mocap under matched conditions.

\item A zero-shot evaluation on real scans, scanned houses and held-out rooms under one protocol, demonstrating the importance of training data for generalization beyond the training environments.

\end{itemize}

\section{Related Work}
\label{sec::related}

\noindent\textbf{Text-to-motion.}
Text-to-motion models learn from motion capture~\cite{mahmood2019amass} paired with language~\cite{plappert2016kit,guo2022humanml3d}, using diffusion~\cite{tevet2023mdm,zhang2024motiondiffuse}, token-based~\cite{zhang2023t2mgpt,guo2024momask}, or flow matching. Although they can generate motions aligned well with the text, without explicit scene conditioning, they cannot ground an instruction in the room's objects. We use the motion-text evaluator of~\cite{guo2022humanml3d} only as a secondary check (\cref{sec::quality}); our primary metric tests scene-grounded task success.

\vspace{2pt}\noindent\textbf{Human-scene interaction from motion capture.}
Scene-aware methods use geometry and human-scene interaction data. PROX~\cite{hassan2019prox} supports scene-constrained pose recovery; SAMP~\cite{hassan2021samp} and COUCH~\cite{zhang2022couch} capture interactions with furniture. HUMANISE~\cite{wang2022humanise} aligns AMASS motion with ScanNet scenes and language, while TRUMANS~\cite{jiang2024trumans} and LINGO~\cite{jiang2024lingo} provide longer interaction recordings. Motion generators~\cite{wang2021synthesizing,huang2023scenediffuser,wang2024affordmotion,cen2024text_scene,yi2024tesmo,sceneadapt,infbagel,scemos} condition on meshes, point clouds, or other 3D scene representations.
Scene-aligned motion across diverse rooms requires substantial capture or data preparation, and many methods assume explicit geometry during inference.
\method instead learns from verified video-generated motion and accepts geometry reconstructed from RGB or measured depth.

\vspace{2pt}\noindent\textbf{Motion from video.}
Monocular body recovery~\cite{kocabas2020vibe,goel2023humans4d,shin2024wham,shen2024gvhmr} turns video into motion, and web or generated video has been used as motion data at scale~\cite{vimogen,comovi,videomdm,huang2025moveIn2d}.
However, such data may lack metric scene geometry and explicit verification that recovered motion satisfies its instruction.
Our clips are prompted on a known image with a chosen instruction and kept only when its goal is met in metric 3D.

\vspace{2pt}\noindent\textbf{Video and world models for HSI.}
Video generators~\cite{blattmann2023svd,wan2025} can animate people in an image, while world models~\cite{bruce2024genie,agarwal2025cosmos} simulate environments and their dynamics.
ZeroHSI~\cite{li2024zerohsi} and FantasyHSI~\cite{fantasyhsi} optimize a body per clip against generated video, and Target-Aware Video Diffusion~\cite{kim2025targetaware} steers the actor to a masked target.
World2Motion~\cite{world2motion} predicts scene-aware motion and video from one image and a sentence with a 16\,B world model, at 157\,s per clip and with motion relative to the initial root.
GRAIL~\cite{grail} also uses video generation offline to produce motion data, but relies on known metric 3D scenes for humanoid robot training. \method instead learns from verified video-generated motions without requiring known 3D scenes, training a $16.6$\,M-parameter model that runs in $0.12$\,s.

\section{Method}
\label{sec::method}

\subsection{Problem Setting}
\label{sec::setting}

The input is a photograph $\bm{I}$ of a room with one person in it and a sentence $s$, and the output is a motion $\bm{X}\in\mathbb{R}^{\hat{T}\times135}$: for each frame the root height, the planar root velocity and the rotations of the $22$ SMPL-X body joints~\cite{pavlakos2019smplx} in the 6-D representation~\cite{zhou2019continuity}, from which metric 3D body motion is reconstructed.
All quantities are expressed in one gravity-aligned canonical frame, whose origin is the initial pelvis projected onto the floor, whose vertical axis is gravity and whose heading is the person's initial facing.
The model receives three inputs, two from $\bm{I}$: the initial pose $\bm{q}_0$, an SMPL-X body in that frame, which we assume given; the room without the person, a point cloud $\bm{P}$ of $4{,}096$ points carrying position, color and DINOv2 features, from any metric depth source; and the sentence $s$. The mapping has three learned parts,
\begin{equation}
\label{eq::decomp}
\begin{cases}
(\hat{\bm{p}},\hat{\bm{r}})=g(\bm{P},s),\\
\hat{T}=d(s,\hat{\bm{p}}),\\
\bm{X}=f(s,\bm{q}_0,\hat{\bm{p}},\bm{G}, \hat{T}).
\end{cases}
\end{equation}
The grounder $g$ returns the target as a point $\hat{\bm{p}}\in\mathbb{R}^2$ on the floor and a region $\hat{\bm{r}} \in [0,1]^{4096}$, the probability that each point belongs to the named object.
$\hat{\bm{p}}$ represents the soft centroid of $\hat{\bm{r}}$ and an action-dependent offset. The length predictor $d$ chooses the number of frames from the sentence and the target distance. The motion model $f$ is conditioned on a height map $\bm{G}(\bm{P},\hat{\bm{r}})$ in which each cell carries its point heights, occupancy and $\hat{\bm{r}}$ as one of its channels (\cref{sec::model}).
All three are trained on the corpus generated by the data engine (\cref{sec::engine}). The grounder additionally uses labeled renders of scanned rooms. During motion-model training, the true point and region replace $\hat{\bm{p}}$ and $\hat{\bm{r}}$.

\begin{table*}[t]\centering\small
\setlength{\tabcolsep}{2.4pt}
\caption{\textbf{Zero-shot success rate} (SR, \%), mean over three seeds ($\pm$ standard deviation). \emph{Pipeline}: with the grounder's target; \emph{oracle}: with the GT end position (upper bound). ScanNet: $1{,}723$ HUMANISE clips in $63$ real scans, depth rendered from the scan's mesh, at the fixed and the predicted length; \emph{Start on} / \emph{Approach}: the clips that start on the target ($597$ sit and lie clips whose GT motion moves less than $0.3$\,m) or move to it ($840$ walk and sit clips); \emph{VGGT-$\Omega$}: depth estimated from the RGB view. HM3D ($71$ clips, two seeds) and held-out rooms ($724$): three samples per seed.}
\label{tab::main}
\begin{tabular}{lccccccccccccc}
\toprule
 & \multicolumn{11}{c}{Pipeline (view + sentence)} & \multicolumn{2}{c}{Oracle, ScanNet} \\
\cmidrule(lr){2-12}\cmidrule(lr){13-14}
 & \multicolumn{7}{c}{ScanNet, fixed length} & \multicolumn{2}{c}{ScanNet} & & & & \\
\cmidrule(lr){2-8}\cmidrule(lr){9-10}
Model & Lie & Sit & Stand up & Walk & Avg. & Start on & Approach & predicted & VGGT-$\Omega$ & HM3D & Held-out & fixed & predicted \\
\midrule
W/o scene & 53.4 & \cellcolor{second}56.3 & \cellcolor{second}91.8 & \cellcolor{best}\textbf{65.4} & \cellcolor{second}66.7\pmstd{0.4} & 53.0 & \cellcolor{best}\textbf{66.4} & \cellcolor{second}67.7\pmstd{0.3} & \cellcolor{second}55.7\pmstd{1.3} & \cellcolor{second}43.5 & \cellcolor{best}\textbf{64.9} & \cellcolor{best}\textbf{91.2}\pmstd{1.4} & \cellcolor{best}\textbf{91.5}\pmstd{1.3} \\
W/o target region & \cellcolor{second}60.8 & 52.0 & 90.1 & \cellcolor{second}64.0 & \cellcolor{second}66.7\pmstd{2.7} & \cellcolor{second}53.2 & \cellcolor{second}64.5 & 67.4\pmstd{3.1} & 54.6\pmstd{2.6} & \cellcolor{best}\textbf{44.0} & \cellcolor{second}64.6 & \cellcolor{second}89.5\pmstd{5.5} & \cellcolor{second}89.2\pmstd{4.3} \\
Ours & \cellcolor{best}\textbf{72.6} & \cellcolor{best}\textbf{70.7} & \cellcolor{best}\textbf{93.9} & 62.5 & \cellcolor{best}\textbf{74.9}\pmstd{6.2} & \cellcolor{best}\textbf{71.9} & 63.6 & \cellcolor{best}\textbf{76.0}\pmstd{5.9} & \cellcolor{best}\textbf{67.9}\pmstd{6.0} & 41.7 & 59.8 & 86.9\pmstd{7.1} & 85.9\pmstd{7.1} \\
\bottomrule
\end{tabular}
\vspace{-1.5em}
\end{table*}

\begin{table*}[t]\centering\small
\setlength{\tabcolsep}{2.9pt}
\caption{\textbf{Comparison with methods trained on mocap data}, SR (\%) under one evaluation protocol. \emph{ScanNet}: the $279$ clips of the official HUMANISE test scenes, each method with its own input. \emph{One view}: from our view, the scan-based methods with the target from the GT motion. \emph{Outside ScanNet}: our held-out rooms and HM3D houses with the same targets. FID and R-Prec.: HumanML3D evaluator~\cite{guo2022humanml3d} against the GT motion at our clip length, GT-length clips temporally resampled alike (GT half against half: $0.38$); physical metrics as in \cref{tab::quality}; time per clip of the released code on an RTX PRO 5000. Mean over three seeds (ours; two in HM3D) and samples (Cen et al.).}
\label{tab::afford}
\resizebox{\textwidth}{!}{%
\begin{tabular}{llcccccccccccccc}
\toprule
 & & \multicolumn{6}{c}{ScanNet, SR$\uparrow$} & \multicolumn{2}{c}{Outside ScanNet$\uparrow$} & \multicolumn{2}{c}{Text-motion} & \multicolumn{3}{c}{Physical$\downarrow$} & \\
\cmidrule(lr){3-8}\cmidrule(lr){9-10}\cmidrule(lr){11-12}\cmidrule(lr){13-15}
 & & \multicolumn{5}{c}{Own input} & One & & & & & & & & \\
\cmidrule(lr){3-7}
Method & Input & Lie & Sit & Stand up & Walk & Avg. & view & Held-out & HM3D & FID$\downarrow$ & R-Prec.$\uparrow$ & Skate & Pen. & Coll. & Time$\downarrow$ \\
\midrule
Afford-Motion & scan & \cellcolor{best}\textbf{95.7} & 58.6 & 67.6 & \cellcolor{second}57.1 & 69.8 & 67.0 & 11.7 & 3.8 & \cellcolor{second}1.59 & 0.453 & 0.220 & \cellcolor{second}0.350 & \cellcolor{second}0.323 & 9.6\,s \\
Cen et al. & scan, boxes & \cellcolor{second}78.3 & \cellcolor{second}67.9 & 64.4 & \cellcolor{best}\textbf{88.9} & \cellcolor{best}\textbf{74.9} & \cellcolor{second}67.5 & 6.6 & 12.9 & \cellcolor{best}\textbf{0.92} & 0.445 & \cellcolor{best}\textbf{0.109} & \cellcolor{best}\textbf{0.207} & \cellcolor{best}\textbf{0.175} & \cellcolor{second}1.1\,s \\
LINGO & view & 8.5 & 46.6 & \cellcolor{best}\textbf{100.0} & 48.6 & 50.9 & 50.9 & 45.2 & \cellcolor{best}\textbf{45.1} & 6.78 & \cellcolor{second}0.494 & 0.236 & 0.459 & 0.341 & 2.2\,s \\
Kimodo & no scene & 74.5 & 46.6 & 88.2 & 20.0 & 57.3 & 57.3 & \cellcolor{second}55.3 & 25.0 & 6.53 & 0.461 & 0.268 & 0.639 & 0.582 & 2.0\,s \\
Ours & view & 74.5 & \cellcolor{best}\textbf{69.5} & \cellcolor{second}98.0 & 55.5 & \cellcolor{second}74.4 & \cellcolor{best}\textbf{74.4} & \cellcolor{best}\textbf{60.8} & \cellcolor{second}39.5 & 3.78 & \cellcolor{best}\textbf{0.499} & \cellcolor{second}0.141 & 0.515 & 0.446 & \cellcolor{best}\textbf{0.12}\,s \\
\bottomrule
\end{tabular}}
\vspace{-1.5em}
\end{table*}

\begin{figure*}[t]
\centering
\includegraphics[width=\textwidth]{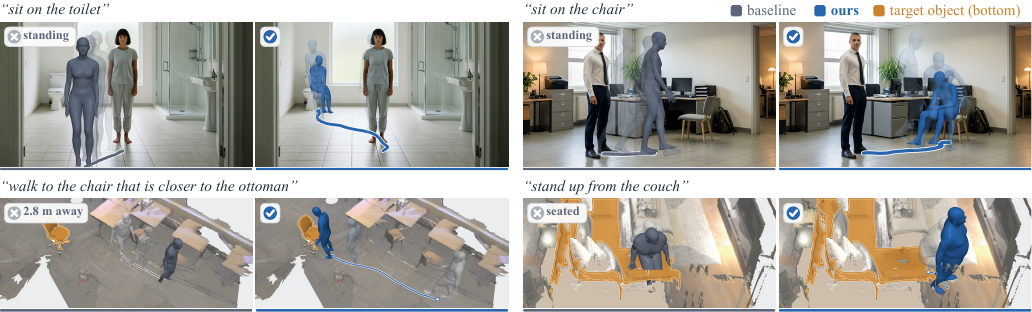}
\vspace{-2em}
\caption{\textbf{Against models trained on HUMANISE}, where all seeds of ours succeed and the baseline fails. Top: held-out photographs, the model without the target region in the oracle setting, trained on HUMANISE (left) or on our clips (right). Bottom: HUMANISE test scenes, Afford-Motion (left) against ours.}
\label{fig::cmp}
\vspace{-1.5em}
\end{figure*}
\subsection{Counterfactual Data Engine}
\label{sec::engine}

\noindent\textbf{Input images and instruction sets.}
The engine turns a video generator into training data: for one room and one initial pose, it prompts the generator with several instructions and retains motions that verifiably carry them out (\cref{fig::overview}a).
Generated rooms are drawn by Qwen-Image~\cite{qwenimage2025} from $47$ templates (Fig.~7 in the supplement). Qwen-Image-Edit then removes the person to generate a background image and inserts a person standing, seated or lying, so the same room appears with several initial poses. HM3D~\cite{ramakrishnan2021hm3d} supplies rendered views of scanned training houses, whose meshes the model never sees, into which a person is inserted standing beside, seated on or lying on the target.
An image is used only if OWLv2~\cite{minderer2023owlv2} detects the target object exactly once and the person is fully visible (Appendix~B in the supplement).
Each image then receives an instruction set, all instructions whose preconditions it meets: walk to, sit on, lie on, stand up from, stay, turn, go around an obstacle, refer to one of two identical seats by side or color, and climb onto or sit on top of furniture.
Each image thus gives counterfactual pairs~\cite{kaushik2020counterfactual}: one room and initial pose, several motions differing only in the instruction.

\vspace{4pt}\noindent\textbf{From pixels to metric 3D.}
Each instruction of a set is rendered by Wan~2.2 image-to-video~\cite{wan2025}, $97$ frames at $16$\,fps and 1024 by 768, and the clip is then recovered in one metric frame.
VGGT-$\Omega$~\cite{wang2026vggtomega} first estimates the focal length from four video frames. GVHMR~\cite{shen2024gvhmr} recovers the SMPL-X body under that camera, and the scene is back-projected using the same camera parameters, placing the body and room in a common 3D frame. The scene comes from the background image, the first frame with the person removed by Qwen-Image-Edit. VGGT-$\Omega$ predicts the background depth up to scale and the fitted body provides the scale as the median ratio of the depth of the body to the predicted depth over the pixels the body covers. We sample $4{,}096$ points with their color and a DINOv2 feature~\cite{oquab2024dinov2}.
The floor is fitted under the standing feet or, for lying clips and clips on furniture, from the scene.
The stored caption describes what the recovered motion did, not what the prompt asked. Turn directions are rewritten from the measured heading change, and relational captions are written from the instance the person reached, measured from the final frames.

\vspace{4pt}\noindent\textbf{Filtering and continuation.}
In this metric frame, whether a clip carried out its instruction becomes a geometric check.
A clip passes the filters only if the final pelvis ends within an action-dependent distance of the target's 3D box, the final posture matches the action, the camera is static, the scene does not change, there is exactly one person, and the body fit agrees with the 2D keypoints. \cref{fig::motivation} shows a rejected clip. A rejected instruction is regenerated with new seeds; after four failures, its input image is retired and replaced.
Every accepted clip also extends the instruction sets: its last frame becomes a new input image whose person is already seated, lying, standing on a table or at the far end of the room, and $2{,}024$ of the $4{,}262$ full training clips are such continuation clips.
We also cut the last $1.5$\,s of each sit and lie clip into a \emph{static clip} that starts and ends in the posture.
From $10{,}712$ instructions over $1{,}539$ rooms, the video generator produces $21{,}657$ clips, regenerations included, and the filters keep $6{,}302$ ($29\%$).
We use one fixed, room-disjoint split: $5{,}042$ training clips ($4{,}262$ full clips, $362$ of them in HM3D houses, plus $780$ static clips) and $724$ test clips in $139$ held-out rooms (Tab.~7 in the supplement).

\subsection{Scene-Aware Motion Model}
\label{sec::model}

\noindent\textbf{Scene as a height map.}
The motion model is trained mostly in generated rooms and tested in real ones, so its scene representation must work in both.
To reduce sensitivity to appearance differences between generated and real scenes, the model represents the scene only through a two-scale height map $\bm{G}$ of the cloud $\bm{P}$: a $12{\times}12$ grid of $0.5$\,m cells covering a $6$\,m by $6$\,m area around the initial position, each carrying the minimum, mean and maximum point heights and occupancy, and a $0.25$\,m grid over the central $3$\,m by $3$\,m area, where contact with seats and beds occurs (\cref{fig::overview}b).
Each cell becomes one scene token with a Fourier positional encoding.
Apart from the target region described below, the grid contains no explicit object labels. Where to stop, how high to sit and how to pass furniture are inferred from $\bm{G}$.

\vspace{2pt}\noindent\textbf{The target as a region.}
The same grid also encodes the target.
A point alone is insufficient: the grounder's point lies on the object, whereas an action may end $0.3$ to $0.7$\,m from it, depending on the action and the approach side, or the person may be on the target and remain there.
We therefore add one channel to every grid cell, containing the maximum target probability among its points. During training, these probabilities come from the target's detected box lifted into the cloud. At inference, they come from the grounder's predicted region $\hat{\bm{r}}$. However, when trained with the exact target point, the model tends to ignore this channel. We therefore jitter the point by $\mathcal{N}(0,0.3^2)$\,m on half the samples, encouraging the model to rely on the region (\cref{sec::pipeline}).

\vspace{2pt}\noindent\textbf{Generation from the observed pose.}
With the scene and the target as condition tokens, the motion model $f$ is a diffusion transformer~\cite{peebles2023dit} over the frames of $\bm{X}$: six blocks of width $256$ with self-attention across frames, cross-attention to the condition tokens and adaLN-zero modulation by the timestep $\tau$.
Condition tokens comprise scene tokens, one token for the initial pose $\bm{q}_0$, one Fourier-encoded token for $\hat{\bm{p}}$ and frozen T5 encoder~\cite{raffel2020t5} tokens for $s$.
It is trained by rectified flow matching~\cite{lipman2023flowmatching,liu2023rectifiedflow}: with $\bm{X}_\tau=(1-\tau)\bm{\epsilon}+\tau\bm{X}$ and $\tau\sim\mathcal{U}(0,1)$, the network predicts the velocity $\bm{X}-\bm{\epsilon}$.
We fix the first frame by inpainting, as in MDM~\cite{tevet2023mdm}: the noise of frame $0$ is set to the initial pose, keeping frame $0$ clean at every $\tau$ so the motion starts where the person stands in the photograph.
Two auxiliary losses act on the predicted clean motion $\hat{\bm{X}}=\bm{X}_\tau+(1-\tau)\bm{v}$: the integrated root path must end at the target, and an end-pose loss requires the final posture to match the action.
The height map is a strong cue, since a raised surface under a seated initial pose is, in the corpus, usually followed by standing up, so the model may rely on this correlation rather than the instruction.
We drop the sentence with probability $0.1$ for classifier-free guidance~\cite{ho2022cfg} with scale $1.5$ and drop the scene tokens with probability $0.3$ to reduce reliance on scene-specific correlations. Caption augmentation also describes static clips by their goal (``sit on the sofa'', not ``stay seated''); nevertheless, the height map overrides the sentence for seated and lying initial poses in one of three training seeds (Tab.~8 in the supplement).
Sampling takes $16$ Euler steps.

\vspace{2pt}\noindent\textbf{Grounding, length prediction and training.}
The grounder $g$ ($1.1$\,M parameters, Appendix~G in the supplement) predicts a per-point target logit from the scene points and the sentence; it is trained on the corpus end points and on $72{,}383$ rendered views with target-mask annotations from HM3D houses and of $600$ ScanNet scans disjoint from evaluation.
The length predictor $d$, a two-layer MLP, regresses $\log T$ with an error of $6.7$ frames on held-out rooms.
To accommodate predicted lengths that exceed the actual action duration, last-frame padding extends a training clip with probability $0.5$ by $8$ to $56$ frames by repeating its final pose, allowing the model to learn to complete the action and then remain still.
The motion model is trained from scratch for $12{,}000$ steps with a batch size of $64$ and EMA weights, taking about two hours on one GPU, and has $16.6$\,M trainable parameters excluding the frozen T5-small and DINOv2-S encoders. Including VGGT-$\Omega$ and the grounder, the end-to-end inference pipeline takes $122$\,ms on an RTX PRO 5000.

\section{Experiments}
\label{sec::exp}
\subsection{Setup}
\label{sec::setup}

\vspace{1pt}\noindent\textbf{Training and benchmarks.}
Every model is trained on the fixed split described in \cref{sec::engine} using the recipe of \cref{sec::model}, and we report the mean over three seeds (two for some ablations).
No test set contributes a training clip, so all evaluations are zero-shot.
Our main benchmark comprises $1{,}723$ HUMANISE clips~\cite{wang2022humanise} from $63$ real ScanNet scans~\cite{dai2017scannet} (walk $751$, sit $469$, lie $224$, stand up $279$), including $279$ clips from the official HUMANISE test scenes.
For each clip, we render a single RGB-D view of the ScanNet scene rather than using its full mesh, without the person and with the same placement procedure as our training images. We unproject the depth using the true camera intrinsics (\cref{sec::pipeline} also evaluates depth estimated using VGGT-$\Omega$); the annotated object and the GT end position are used only for evaluation.
Two additional evaluation sets assess generalization to different environments: \textit{HM3D}, comprising $71$ clips generated by our engine in $8$ scanned houses, rendered in the same way and evaluated with models trained without them, and the $724$ test clips from our split in $139$ \textit{held-out rooms}, using the engine's clouds.

\vspace{2pt}\noindent\textbf{Settings and metrics.}
The \emph{pipeline} setting evaluates the full task: the model receives the view, the initial pose, and the sentence, and the grounder predicts the target.
The \emph{oracle} setting replaces the grounder's point with the GT end position, providing the intended target instance and stopping point and thus serving as an upper-bound setting for evaluating the motion model independently of grounding errors.
HUMANISE clips last $1.0$ to $4.4$\,s (median $1.9$), shorter than our generated clips, so we report both fixed action lengths ($49$ frames for stand up, $97$ otherwise) and predicted lengths.
The main metric is task \emph{success rate} (SR): the final body must reach the target location with the posture required by the action, since end-point error alone can reward an incorrect action (sitting beside a table counts as arrival for walk-to).
Postures are determined by root height and torso direction, and locations by distances to the annotated object. Clips that start seated or lying must also remain in place (thresholds in the supplement). We report per-action and mean SR.
\emph{Physical} metrics, measured against the view's cloud, include foot skating, jerk, the share of frames with a lower-body joint more than $3$\,cm below a scene surface (penetration), and the share with a joint pressed sideways into furniture or walls (collision). FID and R-precision from the HumanML3D evaluator~\cite{guo2022humanml3d} compare the generated and GT motions; R-precision is top-1 retrieval among four clips, one per action (chance $0.25$).

\vspace{2pt}\noindent\textbf{Baselines.}
\emph{Afford-Motion}~\cite{wang2024affordmotion} is trained on HUMANISE and takes the scan's point cloud and the sentence, inferring the goal itself; we evaluate its released checkpoints on the $279$ clips in the official HUMANISE test scenes.
\emph{Cen et al.}~\cite{cen2024text_scene} is trained on AMASS and HUMANISE and also takes the scan's ground-truth object boxes, from which ChatGPT selects the target; we use its released test results (ten samples per clip).
\emph{LINGO}~\cite{jiang2024lingo}, trained on mocap data recorded in instrumented rooms, takes an occupancy grid and a goal position; we provide the occupancy grid derived from our single view and the target point predicted by our grounder (the GT end position in Tab.~10 in the supplement).
\emph{Kimodo}~\cite{rempe2026kimodo}, a controllable text-to-motion model, takes no scene geometry; it receives the initial pose as a keyframe and our grounder's point as a root waypoint (the GT end position in Tab.~10 in the supplement).
To isolate the effect of the training data source, we train the same model on $1{,}571$ HUMANISE clips in $89$ ScanNet scans, excluding all test scans (\emph{HUMANISE-trained}).
Within our model, the ``\emph{w/o target region}'' ablation removes the region and the target point jitter, while ``\emph{w/o scene}'' removes the scene input.

\begin{table}[t]\centering\small
\setlength{\tabcolsep}{2.8pt}
\caption{\textbf{Mocap versus generated training data.} The same model and recipe trained on $1{,}571$ HUMANISE clips, as many of our clips, or our full split. Mean SR (\%) over actions and seeds; ScanNet at the fixed length.}
\vspace{-1em}
\label{tab::capture}
\resizebox{\columnwidth}{!}{%
\begin{tabular}{llccccc}
\toprule
 & & Pipeline & \multicolumn{3}{c}{Oracle (GT target)} \\
\cmidrule(lr){3-3}\cmidrule(lr){4-6}
Model & Training data & ScanNet & ScanNet & HM3D & Held-out \\
\midrule
\multirow{3}{*}{W/o scene} & HUMANISE, 1,571 & 75.2 & 93.0 & 34.7 & 39.5 \\
 & ours, 1,571 & 62.6 & 86.8 & 97.1 & 92.0 \\
 & ours, 5,042 & 66.7 & 91.2 & 100.0 & 92.4 \\
\midrule
\multirow{3}{*}{W/o region} & HUMANISE, 1,571 & 57.2 & 90.3 & 17.9 & 28.6 \\
 & ours, 1,571 & 62.5 & 82.7 & 91.3 & 89.9 \\
 & ours, 5,042 & 66.7 & 89.5 & 96.2 & 88.0 \\
\bottomrule
\end{tabular}}
\vspace{-1.5em}
\end{table}

\subsection{Zero-Shot Results on Real Scans}
\label{sec::pipeline}

\noindent\textbf{Main result.}
With a motion model trained only on generated clips, \method carries out instructions in real scans it has never seen (\cref{tab::main}): in the pipeline setting it reaches a mean SR of $74.9\%$ on ScanNet at the fixed length and $76.0\%$ at its own predicted length, against $66.7\%$ for the models without the target region and without the scene, with the same grounder; in the oracle setting, every model reaches $87$ to $91\%$, so most of the remaining gap lies in grounding.
The target region explains the gain, which comes from sitting and lying.
Most HUMANISE sit and lie clips start already seated or lying on the target ($373$ of $469$ and all $224$), while the grounder's point lies on the object, so a model that follows the point gets up and walks to it.
Our model remains on the region: on these clips it succeeds in $71.9\%$ against $53.2$ and $53.0\%$, whereas on the clips that move to the target the three models are within three points.
Target-point jitter encourages the model to use the region (\cref{tab::abl_model}): without jitter, pipeline SR is $66.3\%$, compared with $74.9\%$ with $0.3$\,m jitter, although oracle SR decreases from $91.5$ to $86.9\%$.
On HM3D and our held-out rooms, the region brings no gain (\cref{tab::main}).

\vspace{4pt}\noindent\textbf{Without the scan's depth.}
Our lead grows when the depth comes from the RGB view: with VGGT-$\Omega$'s estimate, scaled by the body (supplement), our pipeline SR drops from $74.9\%$ to $67.9\%$, and that of \emph{w/o target region} and \emph{w/o scene} from $66.7\%$ to $54.6\%$ and $55.7\%$, respectively (\cref{tab::main}).
In the oracle setting, ours retains most of its SR ($84.2\%$ against $86.9\%$): suggesting that the additional performance loss comes primarily from grounding errors.

\begin{table}[t]\centering\small
\setlength{\tabcolsep}{3.2pt}
\caption{\textbf{Motion quality on ScanNet}, mean over three seeds; metrics as in \cref{sec::setup} (Skate: foot skating; Pen.: penetration; Coll.: collision). Pen.\ and Coll.\ are measured against the single-view cloud, which over-reports, so the GT motion gives the lower bound; the GT FID is between its two halves.}
\vspace{-1em}
\label{tab::quality}
\resizebox{\columnwidth}{!}{%
\begin{tabular}{lcccccccc}
\toprule
 & Skate$\downarrow$ & Jerk & \multicolumn{2}{c}{Pen.$\downarrow$} & \multicolumn{2}{c}{Coll.$\downarrow$} & FID$\downarrow$ & R-Prec.$\uparrow$ \\
\cmidrule(lr){4-5}\cmidrule(lr){6-7}
 & & & all & lie & all & walk & & \\
\midrule
HUMANISE GT & 0.103 & 8.99 & 0.150 & 0.018 & 0.102 & 0.088 & 0.08 & 0.457 \\
\midrule
\multicolumn{9}{l}{\textit{Pipeline (view + sentence)}} \\
W/o scene & 0.259 & 9.67 & 0.614 & 0.860 & 0.486 & 0.437 & 4.22 & \cellcolor{best}\textbf{0.471} \\
W/o region & \cellcolor{second}0.198 & 10.32 & \cellcolor{second}0.580 & \cellcolor{second}0.741 & \cellcolor{second}0.480 & \cellcolor{second}0.412 & \cellcolor{second}3.52 & 0.462 \\
Ours & \cellcolor{best}\textbf{0.154} & 10.04 & \cellcolor{best}\textbf{0.461} & \cellcolor{best}\textbf{0.697} & \cellcolor{best}\textbf{0.377} & \cellcolor{best}\textbf{0.357} & \cellcolor{best}\textbf{3.33} & \cellcolor{second}0.464 \\
\midrule
\multicolumn{9}{l}{\textit{Oracle (GT end position)}} \\
W/o scene & 0.204 & 8.71 & \cellcolor{second}0.366 & 0.841 & \cellcolor{second}0.291 & \cellcolor{second}0.242 & \cellcolor{second}2.89 & \cellcolor{best}\textbf{0.479} \\
W/o region & \cellcolor{second}0.157 & 9.24 & \cellcolor{best}\textbf{0.323} & \cellcolor{second}0.690 & \cellcolor{best}\textbf{0.268} & \cellcolor{best}\textbf{0.203} & \cellcolor{best}\textbf{2.46} & 0.472 \\
Ours & \cellcolor{best}\textbf{0.141} & 9.67 & \cellcolor{second}0.366 & \cellcolor{best}\textbf{0.679} & 0.304 & 0.251 & 3.05 & \cellcolor{second}0.475 \\
\bottomrule
\end{tabular}}
\vspace{-1.5em}
\end{table}

\subsection{Comparison with Mocap-Trained Methods}
\label{sec::sota}

\noindent\textbf{Prior methods.}
The scan-based methods are on par with ours on ScanNet with their original inputs (\cref{tab::afford}; protocol in the supplement).
On the official HUMANISE test scenes, with the full scan, Afford-Motion and Cen et al.\ reach $69.8\%$ and $74.9\%$, against $74.4\%$ for \method, which uses one view and is trained without HUMANISE motion or scanned meshes.
Where the full scan helps, the scan-based methods lead: Cen et al.\ on walking ($88.9\%$ against $55.5\%$), since it picks the target among ground-truth boxes while our grounder searches one view, Afford-Motion on lying, and both in penetration, collision and FID, since they see every surface and were trained on HUMANISE motion.
Ours leads them on standing up ($98.0\%$ against $67.6$ and $64.4\%$; \cref{fig::cmp}) and in R-precision, taking $122$\,ms against $1.1$ to $9.6$\,s.
With our view and GT targets, they drop to $67.0\%$ and $67.5\%$, versus $85.8\%$ for ours. Outside ScanNet, Afford-Motion and Cen et al., fall to at most $12.9\%$ even with GT targets, against $60.8$ and $39.5\%$ for ours with predicted targets in held-out rooms and HM3D, respectively.
The view costs them at most $7$ points, while other rooms cost $55$ to $63$ more, including HM3D houses rendered like ScanNet: their training data limit them far more than their input.
LINGO and Kimodo, not trained on HUMANISE, degrade less outside ScanNet but stay below ours, except LINGO in HM3D houses ($45.1\%$); with the GT end position, LINGO comes within $12$ points of ours on ScanNet and Kimodo within $1$ (Tab.~10 in the supplement), so their gaps partly reflect differences in goal specification; LINGO never generates lying poses, and Kimodo, without scene input, ends $56\%$ of walks seated on the target object.

\vspace{1pt}\noindent\textbf{Mocap versus generated data.}
A controlled comparison attributes the gap outside ScanNet to the data: \cref{tab::capture} trains the same model and recipe on HUMANISE mocap data and an equal number of our clips.
On ScanNet, HUMANISE training benefits the scene-agnostic model, leading by $6$ points in the oracle and $13$ in the pipeline setting.
Outside ScanNet, however, its oracle SR is $34.7\%$ in HM3D houses and $39.5\%$ in our held-out rooms, versus $97.1\%$ and $92.0\%$ with our clips. The model without the target region shows an even larger gap, reaching only $17.9$ and $28.6\%$ with HUMANISE training.
Instructed to sit, this model ends standing in $59$ and $68\%$ of the held-out clips in its two seeds (ours $1$ to $3\%$; \cref{fig::cmp}, top).
A similar gap appears in HUMANISE-trained methods: in the oracle setting, Afford-Motion and Cen et al.\ end in the required posture in only $55\%$ and $41\%$ of our held-out clips, versus $93\%$ for ours (supplement). This shows stronger cross-domain generalization with our video-generated data.

\begin{table}[t]\centering\small
\setlength{\tabcolsep}{3.4pt}
\caption{\textbf{Training data.} Scene-agnostic model in the oracle setting, mean SR (\%) over actions and seeds; ScanNet at the fixed / predicted length. \emph{Filtered}: filtered clips only; \emph{Multi-instr.}: several instructions per image; \emph{Cont.}: continuation clips. Lower rows with every mark are random subsets.}
\vspace{-1em}
\label{tab::abl_data}
\resizebox{\columnwidth}{!}{%
\begin{tabular}{ccccc@{\hspace{8pt}}rcccc}
\toprule
Filtered & Multi-instr. & Cont. & HM3D & Static & Clips & \multicolumn{2}{c}{ScanNet} & HM3D & Held-out \\
\midrule
\cmark & \cmark & \cmark & \cmark & \cmark & 5,042 & 91.2 & 91.5 & 100.0 & 92.4 \\
\midrule
\xmark & \cmark & \cmark & \cmark & \cmark & 6,259 & 84.2 & 90.7 & 98.7 & 93.2 \\
\cmark & \cmark & \cmark & \xmark & \cmark & 4,630 & 88.8 & 88.0 & 100.0 & 93.5 \\
\cmark & \cmark & \cmark & \cmark & \xmark & 4,262 & 90.3 & 88.8 & 98.1 & 92.2 \\
\midrule
\cmark & \xmark & \cmark & \cmark & \cmark & 2,783 & 90.6 & 89.2 & 97.4 & 92.4 \\
\cmark & \cmark & \cmark & \cmark & \cmark & 2,795 & 93.1 & 92.4 & 98.7 & 89.6 \\
\cmark & \cmark & \xmark & \cmark & \cmark & 2,487 & 91.1 & 90.1 & 97.1 & 87.3 \\
\cmark & \cmark & \cmark & \cmark & \cmark & 2,501 & 92.7 & 91.5 & 97.0 & 91.0 \\
\cmark & \cmark & \cmark & \cmark & \cmark & 1,260 & 93.0 & 92.7 & 97.1 & 91.6 \\
\bottomrule
\end{tabular}}
\vspace{-1.5em}
\end{table}

\begin{table}[t]\centering\small
\setlength{\tabcolsep}{3.2pt}
\renewcommand{\arraystretch}{0.92}
\caption{\textbf{Model and inference ablations} on ScanNet, mean SR (\%) over actions and seeds. \emph{Jitter}: of the training target point (m); \emph{Capt. aug.}: caption augmentation; \emph{Padding}: last-frame padding; \emph{Guid.}: guidance scale. The bottom block was run together; its first row repeats our setting.}
\vspace{-1em}
\label{tab::abl_model}
\resizebox{\columnwidth}{!}{%
\begin{tabular}{cccccccccc}
\toprule
Region & Jitter & End-pose & Capt. aug. & Padding & EMA & Guid. & Steps & Pipeline & Oracle \\
\midrule
\cmark & 0.3 & \cmark & \cmark & \cmark & \cmark & 1.5 & 16 & 74.9 & 86.9 \\
\midrule
\xmark & 0 & \cmark & \cmark & \cmark & \cmark & 1.5 & 16 & 66.7 & 89.5 \\
\cmark & 0 & \cmark & \cmark & \cmark & \cmark & 1.5 & 16 & 66.3 & 91.5 \\
\cmark & 0.15 & \cmark & \cmark & \cmark & \cmark & 1.5 & 16 & 72.5 & 88.8 \\
\midrule
\cmark & 0.3 & \xmark & \cmark & \cmark & \cmark & 1.5 & 16 & 69.7 & 81.8 \\
\cmark & 0.3 & \cmark & \xmark & \cmark & \cmark & 1.5 & 16 & 71.2 & 84.7 \\
\cmark & 0.3 & \cmark & \cmark & \xmark & \cmark & 1.5 & 16 & 74.8 & 87.7 \\
\cmark & 0.3 & \cmark & \cmark & \cmark & \xmark & 1.5 & 16 & 74.6 & 87.0 \\
\midrule
\cmark & 0.3 & \cmark & \cmark & \cmark & \cmark & 1.5 & 16 & 74.4 & 84.7 \\
\cmark & 0.3 & \cmark & \cmark & \cmark & \cmark & 1.0 & 16 & 73.1 & 83.5 \\
\cmark & 0.3 & \cmark & \cmark & \cmark & \cmark & 2.0 & 16 & 71.6 & 82.0 \\
\cmark & 0.3 & \cmark & \cmark & \cmark & \cmark & 2.5 & 16 & 67.6 & 77.9 \\
\cmark & 0.3 & \cmark & \cmark & \cmark & \cmark & 1.5 & 8 & 75.6 & 86.5 \\
\cmark & 0.3 & \cmark & \cmark & \cmark & \cmark & 1.5 & 4 & 77.0 & 88.0 \\
\cmark & 0.3 & \cmark & \cmark & \cmark & \cmark & 1.5 & 2 & 78.0 & 89.3 \\
\bottomrule
\end{tabular}}
\vspace{-1.5em}
\end{table}

\subsection{Motion Quality}
\label{sec::quality}

\Cref{tab::quality} reports physical and text-motion metrics on ScanNet, with the GT motion passed through the same code.
Scene conditioning with the target region improves physical plausibility: in the pipeline setting, our model reduces penetration by $24.9\%$ and $20.5\%$ relative to the scene-agnostic model and the model without the region, while also reducing collisions, foot skating and FID.
This holds on clips that move to the target ($0.413$ against $0.560$ and $0.529$), suggesting that the region helps our model stop beside objects rather than walking into them.
In the oracle setting, the models are close (penetration $0.32$ to $0.37$).
R-precision is similar across models and the GT motion.
No model matches the GT motion in foot skating, and lying bodies end $15$ to $28$\,cm too low.

\subsection{Ablation}
\label{sec::ablation}

We examine how the training data (\cref{tab::capture}), filtering (\cref{tab::abl_data}), and target-point jitter (\cref{tab::abl_model}) affect performance.

\noindent\textbf{Training data.}
We ablate the data with the scene-agnostic model in the oracle setting, which isolates the effect of training data from the grounder and target region.
Filtering matters most for real scans (\cref{tab::abl_data}): including the $1{,}217$ clips that the filters rejected leaves the held-out rooms nearly unchanged ($93.2\%$) but lowers ScanNet SR from $91.2$ to $84.2\%$, mostly for sitting. For the model without the region, ScanNet SR also drops from $89.5$ to $78.7\%$ in the oracle and from $66.7$ to $58.1\%$ in the pipeline.
At matched dataset size, retaining multiple instructions per image rather than one increases ScanNet oracle SR by $2.5$ to $4.2$ points across three models, about one standard deviation across seeds, but reduces held-out-room SR by $2.8$ points ($4.2$ for ours in the pipeline).
Size matters less than content: with half or a quarter of the clips, ScanNet oracle SR changes by less than $2$ points.
Removing the $362$ HM3D training clips, which include clips from the evaluated houses, leaves HM3D SR at $100\%$.

\vspace{4pt}\noindent\textbf{Model and inference.}
The height map helps only together with the target region: alone, it gains no SR over no scene input (\cref{tab::main}) and lowers penetration only from $0.614$ to $0.580$, against $0.461$ with the region (pipeline, \cref{tab::quality}).
Among the training components, only the end-pose loss has a clear effect: without it both seeds end $7$ to $11\%$ of the walks seated (ours $1$ to $5\%$), while removing caption augmentation or last-frame padding produces mean SR within the variation across our seeds ($67.8$ to $79.1\%$ in the pipeline), and EMA changes it by less than $1$ point per run.
At inference, the guidance scale $1.5$, fixed before these runs, achieves the highest SR among the four tested values; fewer steps raise SR, but two steps increase jerk by $2.5$ times and FID from $3.33$ to $3.81$.

\section{Conclusion}
\label{sec::conclusion}

We presented \method, a motion model that follows a text instruction in a room seen in one photograph, trained with a counterfactual data engine on verified video-generated clips instead of motion capture.
In unseen real scans it reaches a $75\%$ success rate from one view with scan-derived depth, in $0.12$\,s per motion, and is on par with two scan-based methods on their own benchmark, which drop to at most $13\%$ outside ScanNet, where ours reaches $40$ to $61\%$.
Video-generated clips can thus serve as an alternative to motion capture for scene-aware motion models that generalize beyond the rooms of mocap datasets.

\vspace{4pt}\noindent\textbf{Limitations and future work.}
Grounding is the largest remaining gap ($87$ to $91\%$ in the oracle setting against $75\%$). Standing up onto furniture is challenging: on the $28$ ScanNet clips that end standing on a bed, every model stands up beside the bed.
Foot skating is $50\%$ above the GT motion, floor poses end $6$ to $15$\,cm too low in held-out rooms, and the corpus covers whole-body interaction of a single adult without hand contact. Extending to new actions and rooms needs more prompts, video generation, and verification.

\vspace{4pt}\noindent\textbf{Acknowledgments.}
This work was supported by the U.S. National Science Foundation under Grant No.~2316400.

\FloatBarrier
{\small\bibliographystyle{ieeenat_fullname}\bibliography{references}}

@inproceedings{guo2022humanml3d,
  title={Generating Diverse and Natural {3D} Human Motions from Text},
  author={Guo, Chuan and Zou, Shihao and Zuo, Xinxin and Wang, Sen and Ji, Wei and Li, Xingyu and Cheng, Li},
  booktitle={CVPR}, year={2022}}

@inproceedings{tevet2023mdm,
  title={Human Motion Diffusion Model},
  author={Tevet, Guy and Raab, Sigal and Gordon, Brian and Shafir, Yonatan and Cohen-Or, Daniel and Bermano, Amit H.},
  booktitle={ICLR}, year={2023}}

@article{zhang2024motiondiffuse,
  title={{MotionDiffuse}: Text-Driven Human Motion Generation with Diffusion Model},
  author={Zhang, Mingyuan and Cai, Zhongang and Pan, Liang and Hong, Fangzhou and Guo, Xinying and Yang, Lei and Liu, Ziwei},
  journal={IEEE TPAMI}, volume={46}, number={6}, pages={4115--4128}, year={2024}}

@inproceedings{zhang2023t2mgpt,
  title={{T2M-GPT}: Generating Human Motion from Textual Descriptions with Discrete Representations},
  author={Zhang, Jianrong and Zhang, Yangsong and Cun, Xiaodong and Huang, Shaoli and Zhang, Yong and Zhao, Hongwei and Lu, Hongtao and Shen, Xi},
  booktitle={CVPR}, year={2023}}

@inproceedings{guo2024momask,
  title={{MoMask}: Generative Masked Modeling of {3D} Human Motions},
  author={Guo, Chuan and Mu, Yuxuan and Javed, Muhammad Gohar and Wang, Sen and Cheng, Li},
  booktitle={CVPR}, year={2024}}

@article{plappert2016kit,
  title={The {KIT} Motion-Language Dataset},
  author={Plappert, Matthias and Mandery, Christian and Asfour, Tamim},
  journal={Big Data}, volume={4}, number={4}, pages={236--252}, year={2016}}

@inproceedings{mahmood2019amass,
  title={{AMASS}: Archive of Motion Capture as Surface Shapes},
  author={Mahmood, Naureen and Ghorbani, Nima and Troje, Nikolaus F. and Pons-Moll, Gerard and Black, Michael J.},
  booktitle={ICCV}, year={2019}}

@inproceedings{wang2022humanise,
  title={{HUMANISE}: Language-conditioned Human Motion Generation in {3D} Scenes},
  author={Wang, Zan and Chen, Yixin and Liu, Tengyu and Zhu, Yixin and Liang, Wei and Huang, Siyuan},
  booktitle={NeurIPS}, year={2022}}

@inproceedings{huang2023scenediffuser,
  title={Diffusion-based Generation, Optimization, and Planning in {3D} Scenes},
  author={Huang, Siyuan and Wang, Zan and Li, Puhao and Jia, Baoxiong and Liu, Tengyu and Zhu, Yixin and Liang, Wei and Zhu, Song-Chun},
  booktitle={CVPR}, year={2023}}

@inproceedings{wang2024affordmotion,
  title={Move as You Say, Interact as You Can: Language-guided Human Motion Generation with Scene Affordance},
  author={Wang, Zan and Chen, Yixin and Jia, Baoxiong and Li, Puhao and Zhang, Jinlu and Zhang, Jingze and Liu, Tengyu and Zhu, Yixin and Liang, Wei and others},
  booktitle={CVPR}, year={2024}}

@inproceedings{jiang2024trumans,
  title={Scaling Up Dynamic Human-Scene Interaction Modeling},
  author={Jiang, Nan and Zhang, Zhiyuan and Li, Hongjie and Ma, Xiaoxuan and Wang, Zan and Chen, Yixin and Liu, Tengyu and Zhu, Yixin and Huang, Siyuan},
  booktitle={CVPR}, year={2024}}

@inproceedings{jiang2024lingo,
  title={Autonomous Character-Scene Interaction Synthesis from Text Instruction},
  author={Jiang, Nan and He, Zimo and Wang, Zi and Li, Hongjie and Chen, Yixin and Huang, Siyuan and Zhu, Yixin},
  booktitle={SIGGRAPH Asia}, year={2024}}

@inproceedings{yi2024tesmo,
  title={Generating Human Interaction Motions in Scenes with Text Control},
  author={Yi, Hongwei and Thies, Justus and Black, Michael J. and Peng, Xue Bin and Rempe, Davis},
  booktitle={ECCV}, year={2024}}

@inproceedings{hassan2021samp,
  title={Stochastic Scene-Aware Motion Prediction},
  author={Hassan, Mohamed and Ceylan, Duygu and Villegas, Ruben and Saito, Jun and Yang, Jimei and Zhou, Yi and Black, Michael},
  booktitle={ICCV}, year={2021}}

@inproceedings{hassan2019prox,
  title={Resolving {3D} Human Pose Ambiguities with {3D} Scene Constraints},
  author={Hassan, Mohamed and Choutas, Vasileios and Tzionas, Dimitrios and Black, Michael J.},
  booktitle={ICCV}, year={2019}}

@inproceedings{wang2021synthesizing,
  title={Synthesizing Long-Term {3D} Human Motion and Interaction in {3D} Scenes},
  author={Wang, Jiashun and Xu, Huazhe and Xu, Jingwei and Liu, Sifei and Wang, Xiaolong},
  booktitle={CVPR}, year={2021}}

@inproceedings{cen2024text_scene,
  title={Generating Human Motion in {3D} Scenes from Text Descriptions},
  author={Cen, Zhi and Pi, Huaijin and Peng, Sida and Shen, Zehong and Yang, Minghui and Zhu, Shuai and Bao, Hujun and Zhou, Xiaowei},
  booktitle={CVPR}, year={2024}}

@article{sceneadapt,
  title={{SceneAdapt}: Scene-aware Adaptation of Human Motion Diffusion},
  author={Cho, Jungbin and Kim, Minsu and Kim, Jisoo and Zheng, Ce and Jeni, L{\'a}szl{\'o} A. and Yang, Ming-Hsuan and Yu, Youngjae and Kim, Seonjoo},
  journal={arXiv preprint arXiv:2510.13044}, year={2025}}

@inproceedings{infbagel,
  title={{InfBaGel}: Human-Object-Scene Interaction Generation with Dynamic Perception and Iterative Refinement},
  author={Zou, Yude and Gong, Junji and Gao, Xing and Li, Zixuan and Chen, Tianxing and Zheng, Guanjie},
  booktitle={ICLR}, year={2026}}

@inproceedings{scemos,
  title={{SceMoS}: Scene-Aware {3D} Human Motion Synthesis by Planning with Geometry-Grounded Tokens},
  author={Ghosh, Anindita and Golyanik, Vladislav and Komura, Taku and Slusallek, Philipp and Theobalt, Christian and Dabral, Rishabh},
  booktitle={CVPR}, year={2026}}

@inproceedings{zhang2022couch,
  title={{COUCH}: Towards Controllable Human-Chair Interactions},
  author={Zhang, Xiaohan and Bhatnagar, Bharat Lal and Starke, Sebastian and Guzov, Vladimir and Pons-Moll, Gerard},
  booktitle={ECCV}, year={2022}}

@article{li2024zerohsi,
  title={{ZeroHSI}: Zero-Shot {4D} Human-Scene Interaction by Video Generation},
  author={Li, Hongjie and Yu, Hong-Xing and Li, Jiaman and Wu, Jiajun},
  journal={arXiv preprint arXiv:2412.18600}, year={2024}}

@article{fantasyhsi,
  title={{FantasyHSI}: Video-Generation-Centric {4D} Human Synthesis In Any Scene through A Graph-based Multi-Agent Framework},
  author={Mu, Lingzhou and Wang, Qiang and Jiang, Fan and Wang, Mengchao and Fan, Yaqi and Xu, Mu and Zhang, Kai},
  journal={arXiv preprint arXiv:2509.01232}, year={2025}}

@inproceedings{kim2025targetaware,
  title={Target-Aware Video Diffusion Models},
  author={Kim, Taeksoo and Joo, Hanbyul},
  booktitle={ICLR}, year={2026}}

@inproceedings{huang2025moveIn2d,
  title={{Move-in-2D}: {2D}-Conditioned Human Motion Generation},
  author={Huang, Hsin-Ping and Zhou, Yang and Wang, Jui-Hsien and Liu, Difan and Liu, Feng and Yang, Ming-Hsuan and Xu, Zhan},
  booktitle={CVPR}, year={2025}}

@inproceedings{vimogen,
  title={The Quest for Generalizable Motion Generation: Data, Model, and Evaluation},
  author={Lin, Jing and Wang, Ruisi and Lu, Junzhe and Huang, Ziqi and Song, Guorui and Zeng, Ailing and Liu, Xian and Wei, Chen and Yin, Wanqi and others},
  booktitle={ICLR}, year={2026}}

@article{comovi,
  title={{CoMoVi}: Co-Generation of {3D} Human Motions and Realistic Videos},
  author={Zhao, Chengfeng and Shu, Jiazhi and Zhao, Yubo and Huang, Tianyu and Lu, Jiahao and Gu, Zekai and Ren, Chengwei and Dou, Zhiyang and Shuai, Qing and others},
  journal={arXiv preprint arXiv:2601.10632}, year={2026}}

@article{videomdm,
  title={{VideoMDM}: Towards {3D} Human Motion Generation From {2D} Supervision},
  author={Mann, Amir and Harari, Gal Michael and Keidar, Merav and Litany, Or},
  journal={arXiv preprint arXiv:2606.13364}, year={2026}}

@article{world2motion,
  title={{World2Motion}: Turning Video World Models into {3D} Human Motion Generators},
  author={Tu, Fangyuan and Zhang, Xiangyue and Cai, Yiyi and Peng, Yichen and Li, Kunhang and Zheng, Bo and Wang, Zhixiang and Zhang, Kaipeng and others},
  journal={arXiv preprint arXiv:2609.37004}, year={2026}}

@article{grail,
  title={{GRAIL}: Generating Humanoid Loco-Manipulation from World Models},
  author={Xie, Tianyi and Zhang, Haotian and Park, Jinhyung and Wang, Zi and Wen, Bowen and Li, Jiefeng and Li, Xueting and Ben, Qingwei and Weng, Haoyang and Ye, Yufei and Minor, David and Wang, Tingwu and Jiang, Chenfanfu and Fidler, Sanja and Kautz, Jan and Fan, Linxi and Zhu, Yuke and Luo, Zhengyi and Iqbal, Umar and Yuan, Ye},
  journal={arXiv preprint arXiv:2606.05160}, year={2026}}

@inproceedings{shin2024wham,
  title={{WHAM}: Reconstructing World-grounded Humans with Accurate {3D} Motion},
  author={Shin, Soyong and Kim, Juyong and Halilaj, Eni and Black, Michael J.},
  booktitle={CVPR}, year={2024}}

@inproceedings{shen2024gvhmr,
  title={World-Grounded Human Motion Recovery via Gravity-View Coordinates},
  author={Shen, Zehong and Pi, Huaijin and Xia, Yan and Cen, Zhi and Peng, Sida and Hu, Zechen and Bao, Hujun and Hu, Ruizhen and Zhou, Xiaowei},
  booktitle={SIGGRAPH Asia}, year={2024}}

@inproceedings{goel2023humans4d,
  title={Humans in {4D}: Reconstructing and Tracking Humans with Transformers},
  author={Goel, Shubham and Pavlakos, Georgios and Rajasegaran, Jathushan and Kanazawa, Angjoo and Malik, Jitendra},
  booktitle={ICCV}, year={2023}}

@inproceedings{kocabas2020vibe,
  title={{VIBE}: Video Inference for Human Body Pose and Shape Estimation},
  author={Kocabas, Muhammed and Athanasiou, Nikos and Black, Michael J.},
  booktitle={CVPR}, year={2020}}

@article{wan2025,
  title={Wan: Open and Advanced Large-Scale Video Generative Models},
  author={{Team Wan} and Wang, Ang and Ai, Baole and Wen, Bin and Mao, Chaojie and Xie, Chen-Wei and Chen, Di and Yu, Feiwu and Zhao, Haiming and others},
  journal={arXiv preprint arXiv:2503.20314}, year={2025}}

@article{qwenimage2025,
  title={{Qwen-Image} Technical Report},
  author={Wu, Chenfei and Li, Jiahao and Zhou, Jingren and Lin, Junyang and Gao, Kaiyuan and Yan, Kun and Yin, Sheng-ming and Bai, Shuai and Xu, Xiao and others},
  journal={arXiv preprint arXiv:2508.02324}, year={2025}}

@article{raffel2020t5,
  title={Exploring the Limits of Transfer Learning with a Unified Text-to-Text Transformer},
  author={Raffel, Colin and Shazeer, Noam and Roberts, Adam and Lee, Katherine and Narang, Sharan and Matena, Michael and Zhou, Yanqi and Li, Wei and Liu, Peter J.},
  journal={JMLR}, volume={21}, number={140}, pages={1--67}, year={2020}}

@inproceedings{minderer2023owlv2,
  title={Scaling Open-Vocabulary Object Detection},
  author={Minderer, Matthias and Gritsenko, Alexey and Houlsby, Neil},
  booktitle={NeurIPS}, year={2023}}

@inproceedings{pavlakos2019smplx,
  title={Expressive Body Capture: {3D} Hands, Face, and Body from a Single Image},
  author={Pavlakos, Georgios and Choutas, Vasileios and Ghorbani, Nima and Bolkart, Timo and Osman, Ahmed A. A. and Tzionas, Dimitrios and Black, Michael J.},
  booktitle={CVPR}, year={2019}}

@inproceedings{lipman2023flowmatching,
  title={Flow Matching for Generative Modeling},
  author={Lipman, Yaron and Chen, Ricky T. Q. and Ben-Hamu, Heli and Nickel, Maximilian and Le, Matt},
  booktitle={ICLR}, year={2023}}

@inproceedings{liu2023rectifiedflow,
  title={Flow Straight and Fast: Learning to Generate and Transfer Data with Rectified Flow},
  author={Liu, Xingchao and Gong, Chengyue and Liu, Qiang},
  booktitle={ICLR}, year={2023}}

@inproceedings{peebles2023dit,
  title={Scalable Diffusion Models with Transformers},
  author={Peebles, William and Xie, Saining},
  booktitle={ICCV}, year={2023}}

@article{ho2022cfg,
  title={Classifier-Free Diffusion Guidance},
  author={Ho, Jonathan and Salimans, Tim},
  journal={arXiv preprint arXiv:2207.12598}, year={2022}}

@inproceedings{dai2017scannet,
  title={{ScanNet}: Richly-annotated {3D} Reconstructions of Indoor Scenes},
  author={Dai, Angela and Chang, Angel X. and Savva, Manolis and Halber, Maciej and Funkhouser, Thomas and Nie{\ss}ner, Matthias},
  booktitle={CVPR}, year={2017}}

@inproceedings{ramakrishnan2021hm3d,
  title={{Habitat-Matterport} {3D} Dataset ({HM3D}): 1000 Large-scale {3D} Environments for Embodied {AI}},
  author={Ramakrishnan, Santhosh K. and Gokaslan, Aaron and Wijmans, Erik and Maksymets, Oleksandr and Clegg, Alex and Turner, John and Undersander, Eric and Galuba, Wojciech and Westbury, Andrew and others},
  booktitle={NeurIPS Datasets and Benchmarks Track}, year={2021}}

@article{blattmann2023svd,
  title={{Stable Video Diffusion}: Scaling Latent Video Diffusion Models to Large Datasets},
  author={Blattmann, Andreas and Dockhorn, Tim and Kulal, Sumith and Mendelevitch, Daniel and Kilian, Maciej and Lorenz, Dominik and Levi, Yam and English, Zion and Voleti, Vikram and others},
  journal={arXiv preprint arXiv:2311.15127}, year={2023}}

@inproceedings{zhou2019continuity,
  title={On the Continuity of Rotation Representations in Neural Networks},
  author={Zhou, Yi and Barnes, Connelly and Lu, Jingwan and Yang, Jimei and Li, Hao},
  booktitle={CVPR}, year={2019}}

@inproceedings{bruce2024genie,
  title={Genie: Generative Interactive Environments},
  author={Bruce, Jake and Dennis, Michael and Edwards, Ashley and Parker-Holder, Jack and Shi, Yuge and Hughes, Edward and Lai, Matthew and Mavalankar, Aditi and Steigerwald, Richie and others},
  booktitle={ICML}, year={2024}}

@article{agarwal2025cosmos,
  title={Cosmos World Foundation Model Platform for Physical {AI}},
  author={{NVIDIA} and Agarwal, Niket and Ali, Arslan and Bala, Maciej and Balaji, Yogesh and Barker, Erik and Cai, Tiffany and Chattopadhyay, Prithvijit and others},
  journal={arXiv preprint arXiv:2501.03575}, year={2025}}

@inproceedings{wang2026vggtomega,
  title   = {{VGGT-$\Omega$}},
  author  = {Wang, Jianyuan and Chen, Minghao and Zhang, Shangzhan and Karaev, Nikita and
             Sch{\"o}nberger, Johannes and Labatut, Patrick and Bojanowski, Piotr and
             Novotny, David and Vedaldi, Andrea and Rupprecht, Christian},
  booktitle = {CVPR},
  year    = {2026}
}

@article{oquab2024dinov2,
  title={{DINOv2}: Learning Robust Visual Features without Supervision},
  author  = {Oquab, Maxime and Darcet, Timoth{\'e}e and Moutakanni, Th{\'e}o and Vo, Huy V. and
             Szafraniec, Marc and Khalidov, Vasil and Fernandez, Pierre and
             Haziza, Daniel and Massa, Francisco and El-Nouby, Alaaeldin and
             Assran, Mahmoud and Ballas, Nicolas and Galuba, Wojciech and Howes, Russell and
             Huang, Po-Yao and Li, Shang-Wen and Misra, Ishan and Rabbat, Michael and
             Sharma, Vasu and Synnaeve, Gabriel and Xu, Hu and Jegou, Herv{\'e} and
             Mairal, Julien and Labatut, Patrick and Joulin, Armand and Bojanowski, Piotr},
  journal = {TMLR}, year={2024}}

@inproceedings{kaushik2020counterfactual,
  title={Learning the Difference that Makes a Difference with Counterfactually-Augmented Data},
  author={Kaushik, Divyansh and Hovy, Eduard and Lipton, Zachary C.},
  booktitle={ICLR}, year={2020}}

@article{rempe2026kimodo,
  title={{Kimodo}: Scaling Controllable Human Motion Generation},
  author={Rempe, Davis and Petrovich, Mathis and Yuan, Ye and Zhang, Haotian and Peng, Xue Bin and Jiang, Yifeng and Wang, Tingwu and Iqbal, Umar and Minor, David and de Ruyter, Michael and Li, Jiefeng and Tessler, Chen and Lim, Edy and Jeong, Eugene and Wu, Sam and Hassani, Ehsan and Huang, Michael and Yu, Jin-Bey and Chung, Chaeyeon and Song, Lina and Dionne, Olivier and Kautz, Jan and Yuen, Simon and Fidler, Sanja},
  journal={arXiv preprint arXiv:2603.15546}, year={2026}}

@inproceedings{shi2025caring,
  title     = {{CARING-AI}: Towards Authoring Context-aware Augmented Reality Instruction through Generative Artificial Intelligence},
  author    = {Shi, Jingyu and Jain, Rahul and Chi, Seunggeun and Doh, Hyungjun and Chi, Hyung-gun and Quinn, Alexander J. and Ramani, Karthik},
  booktitle = {Proceedings of the 2025 CHI Conference on Human Factors in Computing Systems},
  year      = {2025},
  articleno = {29},
  numpages  = {23},
  publisher = {Association for Computing Machinery},
  doi       = {10.1145/3706598.3713348}
}

\maketitlesupplementary
\setcounter{topnumber}{3}\setcounter{dbltopnumber}{3}
\appendix

This supplement gives the composition of the corpus and more qualitative results (Appendix~A), the rooms, input images and prompts of the data engine (\cref{sec::supp_rooms}), the behavior of the video generator (\cref{sec::supp_teacher}), the evaluation details (\cref{sec::supp_eval}), the protocols of the compared methods (\cref{sec::supp_protocols}), the inference time (\cref{sec::supp_time}), the grounder (\cref{sec::supp_grounder}), the training details (\cref{sec::supp_train}) and the layout-specific data (\cref{sec::supp_layout}).
The project page shows our motions in held-out images as videos and in interactive 3D, several sentences for one image, the methods of \cref{tab::afford} on the same inputs, clips of the video generator with the motions recovered from them, and failure cases, and links to the inference code of the three networks.

\section{Corpus and Qualitative Results}
\begin{table}[t]\centering\small
\setlength{\tabcolsep}{4pt}
\caption{\textbf{Corpus composition} of the fixed split, by the action recovered from each clip. ``Locomotion'' covers walking to a target, walking, walking back, turning, stairs and jumps; ``Seat and floor'' covers sitting, lying, crouching and sitting on top of furniture, including static clips; ``rise'' covers standing up from a seat, from the floor and onto furniture; ``other'' covers transitions between postures and standing static clips. Static clips are cut from accepted sit and lie clips.}
\label{tab::corpus}
\begin{tabular}{lrr}
\toprule
Group & Train & Test \\
\midrule
Locomotion & 1,191 & 216 \\
Seat and floor & 1,454 & 261 \\
Rise & 1,220 & 175 \\
Other & 397 & 72 \\
\midrule
Full clips & 4,262 & 724 \\
\quad of which in HM3D houses & 362 & 52 \\
\quad of which continuation clips & 2,024 & 377 \\
Static clips & 780 & -- \\
\midrule
Total (rooms) & 5,042 & 724 (139) \\
\bottomrule
\end{tabular}
\end{table}

\cref{tab::corpus} gives the composition of the fixed split.
\begin{figure*}[t]
\centering
\includegraphics[width=\textwidth]{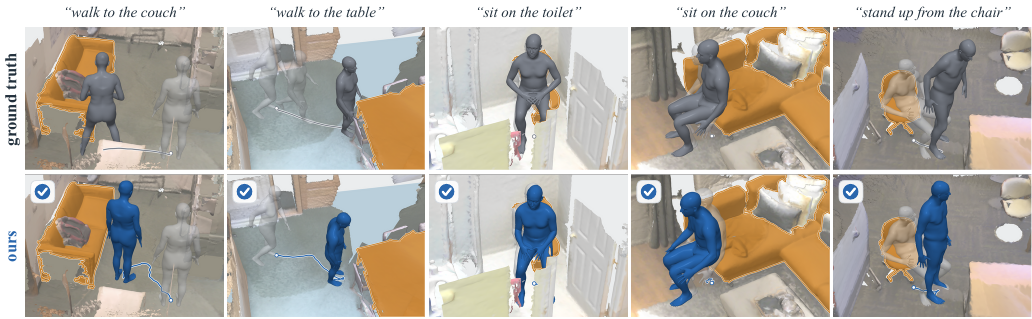}
\caption{\textbf{Real ScanNet scans}, pipeline setting: one rendered view and the sentence as input, the grounder's target and our motion as output. Top: the HUMANISE GT motion; bottom: ours, with one camera per clip (amber: the target object; faint: initial and middle poses; line: pelvis trajectory). Every clip shown succeeds in all three seeds of ours, and both motions shown stay out of the furniture and keep the feet on the floor. The last sentence reads in full ``stand up from the chair that is closer to the ottoman''.}
\label{fig::qual}
\end{figure*}

\begin{figure*}[t]
\centering
\includegraphics[width=\textwidth]{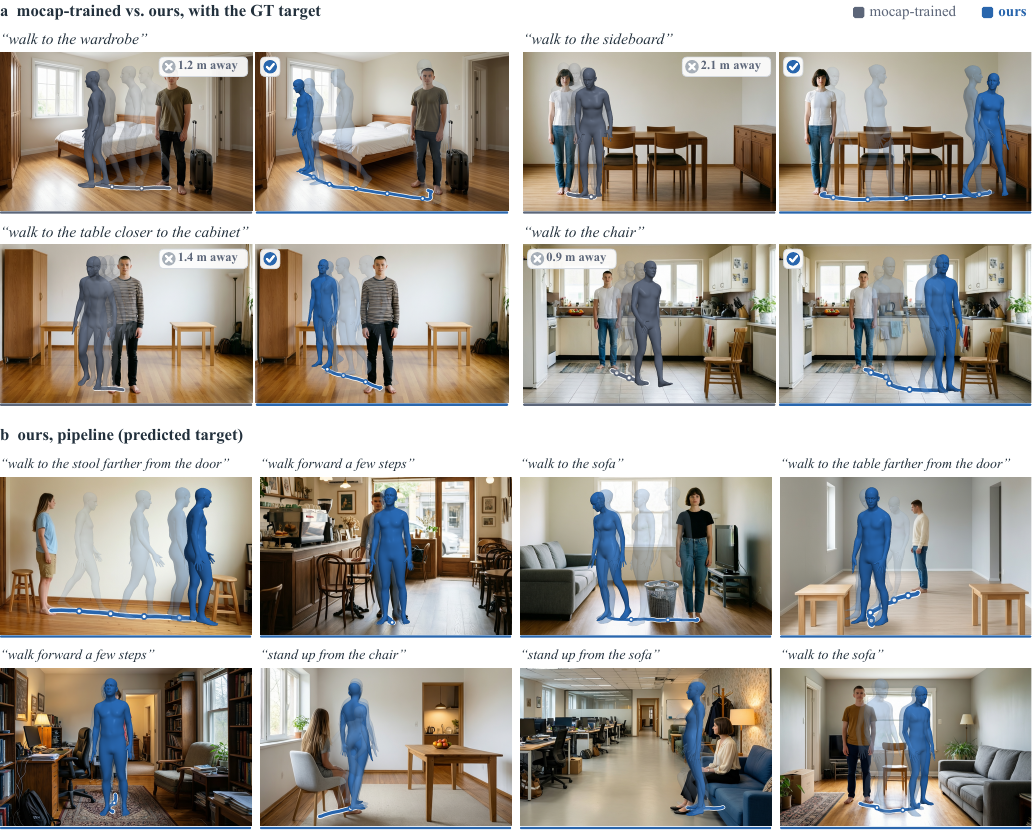}
\caption{\textbf{Held-out generated rooms.} Each motion is drawn in its input image as fading bodies with the pelvis trajectory and a dot every $0.5$\,m; the person in the image is the initial pose. \textbf{(a)}~The model without the target region, with the GT target, trained on HUMANISE (mocap, left) or on our clips (right), on clips where the mocap-trained model fails in both seeds and ours succeeds in all three ($254$ of the $537$ scored held-out clips; the reverse holds for one). Cross: how far from the target object the mocap-trained model stops. \textbf{(b)}~Ours in the pipeline (predicted target), on clips that succeed in all nine held-out runs of \cref{tab::main} (three seeds, three samples each). The renders are new samples; every body of ours shown stays out of the furniture, ends $0.1$ to $0.6$\,m from its target object when it walks to one, and keeps the feet on the floor of the image. Over all $724$ held-out clips, the SR is $88.0\%$ against $28.6\%$ in (a) (\cref{tab::capture}) and $60\%$ in (b) (\cref{tab::main}).}
\label{fig::gallery}
\end{figure*}

\section{Rooms, Input Images and Prompts}
\label{sec::supp_rooms}

\begin{figure*}[t]
\centering
\includegraphics[width=0.92\textwidth]{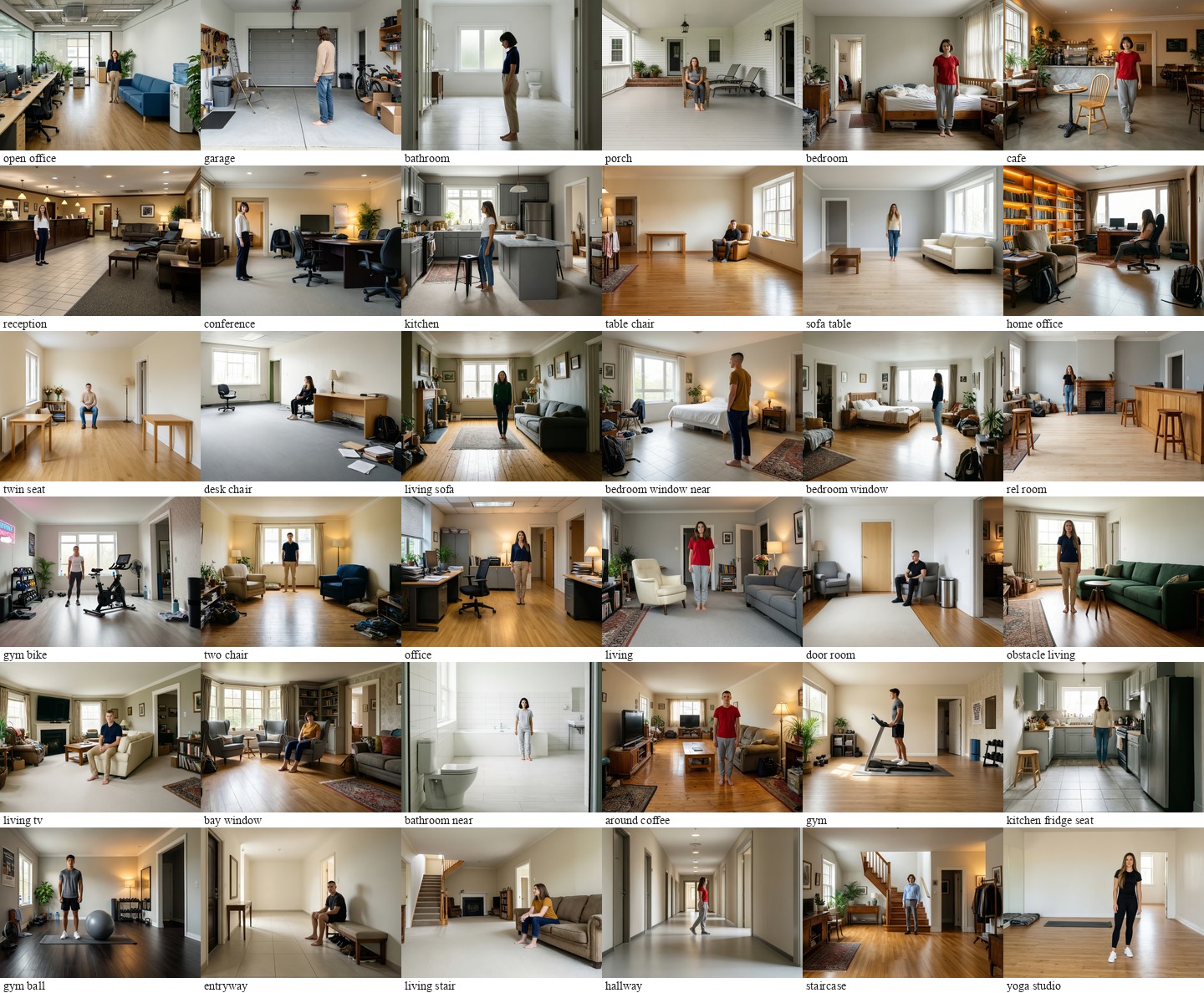}
\caption{\textbf{Input images.} One generated input image for each of $36$ of the $47$ room templates, with the inserted person. Templates fix the room type and the furniture that an action needs (a sofa and a coffee table for ``walk around'', two identical chairs for side and color references, stairs, a doorway); the image generator varies everything else.}
\label{fig::rooms}
\end{figure*}

\cref{fig::rooms} shows one input image per template.
Input images pass four image filters before any video is generated: headroom (the standing person spans at most $78\%$ of the image height and leaves at least $12\%$ above the head), a single detection of the target object, an edge margin of $5\%$ of the image width around the target, and, for walks, a measured floor distance of $1.5$ to $3.0$\,m between the person and the target.
Targets close to a side edge made the generated camera pan to keep the person in view ($19\%$ of clips against $10\%$); bathrooms, whose sink sat at an edge in every image of the original layout, were redrawn with a back-wall layout, which lowered their camera drift from $46\%$ to $12\%$.

\vspace{4pt}\noindent\textbf{Room prompts.}
Each generated input image comes from one Qwen-Image-2512 prompt at $1024{\times}768$ pixels, built from fixed parts in a fixed order, since the order of the parts matters.
For $1{,}770$ of the $1{,}845$ input images it opens with the framing: a wide shot from the far side of the room in which the person is small and visible from head to feet with space above the head, seen from chest height on the person's floor, or, for a lying initial pose, a raised three-quarter view of the bed or sofa.
The room template then describes the room, the furniture that its actions need and the person, who stands one or two steps, a few steps or a room away from the target and, when standing, faces the camera, stands side-on or turns the back to it ($1{,}036$, $196$ and $96$ of the $1{,}328$ standing initial poses).
For $958$ of these, a further sentence asks for a still pose with both feet on the floor, because a person caught in mid-step makes the clip continue that step.
A lens sentence follows ($20$, $24$ or $35$\,mm for $686$, $564$ and $595$ images), then the level of clutter, sparse, lived-in or cluttered ($469$, $811$ and $565$), the last two with four or seven decoration items drawn from a list for the room type, one wall or floor surface and one light, and finally ``One person only.''
The negative prompt lists cropped bodies, more than one person, mirrors, high viewpoints and image artifacts, for $1{,}155$ images also motion (walking, mid-step), and the typical mistakes of each template, \eg, a coffee table in front of the sofa.

\vspace{4pt}\noindent\textbf{Persons.}
The person is a young woman or a young man with one of three hairstyles, six persons drawn uniformly, with no ethnicity named.
They wear one of $15$ casual outfits, one of six business outfits per gender in offices, conference rooms and receptions, or one of five sports outfits per gender in gyms and yoga studios.
Qwen-Image-Edit-2511 removes the person with ``Remove the person from the image completely. Fill in the area behind them naturally with the room background, keeping everything else in the image exactly the same.''; for a seated initial pose it is also told to keep the seat, which the first pass removed with the person in $23\%$ of these images.
It inserts a person with prompts of the form ``Add [person] wearing [outfit], \dots'': for a new initial pose in a generated room, standing still and facing the camera on another side of the room, at least two meters from the targets; in an HM3D view, standing beside the target at its distance from the camera, seated on it or lying on it.
Every insertion ends with ``Keep the room, furniture, camera view and lighting exactly as in the original image.''

\vspace{4pt}\noindent\textbf{Video prompts.}
The prompt to Wan~2.2 has four parts: a request for one person, ``A single person alone in an otherwise empty room, only one person, no other people.''; a sentence that repeats the person and the outfit of the input image and asks that the clothes stay the same and the face stays visible; the instruction sentence; and ``The camera stays completely still and fixed.''
The second part was added after the first $736$ instructions, when clips showed changed clothes and hair over the face; at least $493$ training and $80$ test clips come from these $736$ instructions.
Instruction sentences come from one template per action with the target filled in and end in the state that the clip must reach, \eg, ``The person walks to the sofa, sits down on it and stays seated until the end of the video.''; the short caption of the instruction (``sit on the sofa'') is stored separately and rewritten from the recovered motion (\cref{sec::engine}).
The clip length follows from the measured floor distance to the target at the walking speed of the generator, $0.9$\,m/s, plus a time per action and one second, at $16$\,fps: $49$ to $97$ frames, and $113$ or $129$ for $479$ instructions, $467$ of them with two steps.

\vspace{4pt}\noindent\textbf{Example.}
The input image \texttt{open\_office\_1110} was drawn with
\begin{quote}\footnotesize
WIDE SHOT from the far side of the room, the camera placed well back so that most of the room and a large expanse of empty floor are visible; the person is SMALL in the frame and occupies only a small part of it, at most two thirds of the image height, the ENTIRE body visible from head to feet with generous empty space above the head and visible floor below the feet. Do NOT crop or tightly frame the person. The camera is on the same floor as the person at chest height, looking slightly down at the floor, never from above or from an upper landing. Natural realistic full-length photograph of a modern open office with desks, office chairs, a coffee table and two navy armchairs, large windows onto a city. The lounge seating is on the right side and the nearest desk with its office chair on the left side. a young man with short hair stands on the open floor between them, across the room from the sofa, wearing a pale blue shirt, dark trousers and brown loafers, standing upright and relaxed and facing the camera, NOT sitting, with clear open floor around the person. The person is standing completely STILL at rest, both feet flat on the floor side by side and the weight evenly on both feet, knees straight, arms hanging relaxed at the sides, not walking, not in mid-step, not turning: a calm, static standing pose. Wide-angle 24 mm lens, the whole room visible, an open doorway visible on the far wall, photorealistic interior photograph. A lived-in, decorated room with plants, boxes under a desk, a whiteboard, a printer and a copier; a wood floor; soft daylight from a large window. One person only.
\end{quote}
and its instruction ``sit on the office chair'' was rendered with
\begin{quote}\footnotesize
A single person alone in an otherwise empty room, only one person, no other people. The person is a young man with short hair, wearing a pale blue shirt, dark trousers and brown loafers; they keep exactly these clothes on for the whole video, and their face stays visible with the hair kept away from the face. The person walks to the office chair, sits down on it and stays seated until the end of the video. The camera stays completely still and fixed.
\end{quote}

\section{Behavior of the Video Generator}
\label{sec::supp_teacher}

The behavior of the video generator shaped several design decisions.
It walks to the target object in only $9\%$ of clips from arbitrary placements, and arrival becomes the norm once the person stands far from the target and faces it, which is why the engine places and orients the person before prompting.
It obeys side and color references to one of two identical seats ($72$ of $72$), but a relation to a third object (``the chair near the window'') is at chance, so captions are written from the measured outcome.
A neutral two-seat prompt (``one of the two chairs'') grows a second person in $43\%$ of clips and is not used.
In scanned houses the generator sat on the target seat in all clips and walked to it in $95\%$.
Doors and drawers are excluded as targets because the generator opens them, and kitchen islands because it walks through counter tops.

\section{Evaluation Details}
\label{sec::supp_eval}

\noindent\textbf{ScanNet views.}
Each ScanNet clip is rendered as one RGB-D view of the scan without the person, by a camera placed like those of our training images: $4.9$\,m from the initial pelvis, $0.85$ to $1.35$\,m above the floor and aimed at the person, with a focal length of $1{,}568$ pixels at $1024\times768$, the median of the engine's estimates ($36^\circ$ horizontal field of view).
The camera starts in front of the person and turns around it in $30^\circ$ steps until the whole body, the annotated target object and the recorded path are in view ($38\%$ of the clips keep the front view); when the camera stands outside the room, the geometry between it and the room is culled.
The depth is the rendered z-buffer, unprojected with the true intrinsics, so the view is that of an ideal depth sensor, not a photograph (\cref{sec::pipeline} replaces its depth by VGGT-$\Omega$'s estimate).
The model receives this cloud, the first frame of the HUMANISE motion as the initial pose $\bm{q}_0$ and the HUMANISE sentence; the mesh, the object annotations and, in the pipeline setting, the recorded end position are used only for scoring.

\vspace{4pt}\noindent\textbf{Frame.}
Each ScanNet clip is converted into our gravity-aligned canonical frame with the initial \emph{pelvis joint} at the origin.
An earlier conversion centered the scene on the SMPL-X translation of the first frame, which lies $0.38$\,m from the pelvis after the axis change; with it, ground-truth seated bodies fell inside their annotated seat in $43\%$ of clips, against $98\%$ after the correction.
Every ScanNet number in the paper uses the corrected frame.

\vspace{4pt}\noindent\textbf{Posture classes.}
With the end root height $r$ above the floor and the alignment $u$ of the torso with the vertical: lying if $|u|<0.40$; standing if $r\ge0.50$\,m and $u\ge0.90$; seated if $0.12\le r<0.50$\,m and $u\ge0.60$; on the floor if $r<0.12$\,m and $u\ge0.40$.
The joint-based evaluation used for \cref{tab::afford} uses the pelvis joint: standing if it is at least $0.80$\,m high and $u\ge0.85$, seated between $0.40$ and $0.80$\,m with $u\ge0.60$, lying if $|u|<0.45$; the location criteria are the same.
Location: the horizontal distance from the final pelvis to the nearest vertex of the annotated object is below $0.5$\,m for walk, $0.35$\,m for sit and lie and $0.8$\,m for stand up; a sit or lie clip whose GT motion moves less than $0.3$\,m must also move less than $0.5$\,m.
One case escapes these rules: $28$ ScanNet stand-up clips end standing \emph{on} a bed, and they count as successes under the location criterion even though every model stands up beside the bed, so we report them separately (\cref{sec::conclusion}).

\vspace{4pt}\noindent\textbf{Columns of \cref{tab::main}.}
Except for \emph{Start on} and \emph{Approach}, each cell averages the success rate with equal weight over the actions (on ScanNet the four of the table, in HM3D houses and held-out rooms those with at least $20$ clips) and then over seeds; $\pm$ is the standard deviation of the seed means.
\emph{Start on} and \emph{Approach} are the shares of successful clips among the $597$ ScanNet sit and lie clips whose recorded motion moves less than $0.3$\,m and among the $840$ walk and sit clips that move to the target.
The fixed length is that of our training clips ($49$ frames for standing up, $97$ otherwise, at $16$\,fps); the predicted length is $\hat{T}=d(s,\hat{\bm{p}})$, from the sentence and the distance to the grounder's point, or to the GT end position in the oracle setting.
All three models receive the same initial pose, sentence and grounder output: \emph{w/o scene} conditions on the point $\hat{\bm{p}}$ without any height map, \emph{w/o target region} adds the height map but neither the region channel nor the point jitter, and ours has both.

\begin{table}[t]\centering\small
\setlength{\tabcolsep}{2.2pt}
\caption{\textbf{Seeds.} ScanNet SR (\%) of the three paper models per training seed and action at the fixed length, in the oracle (GT end position) and pipeline settings; Avg.\ is the mean over the four actions.}
\label{tab::seeds}
\resizebox{\columnwidth}{!}{%
\begin{tabular}{llccccc@{\hskip 7pt}ccccc}
\toprule
 & & \multicolumn{5}{c}{Oracle} & \multicolumn{5}{c}{Pipeline} \\
\cmidrule(lr){3-7}\cmidrule(lr){8-12}
Model & Seed & Lie & Sit & Up & Walk & Avg. & Lie & Sit & Up & Walk & Avg. \\
\midrule
\multirow{4}{*}{W/o scene} & 1 & 66.5 & 97.2 & 97.5 & 97.1 & 89.6 & 50.0 & 60.3 & 91.8 & 65.2 & 66.8 \\
 & 2 & 76.3 & 96.8 & 99.3 & 95.1 & 91.9 & 52.7 & 56.5 & 91.4 & 64.6 & 66.3 \\
 & 3 & 82.6 & 90.0 & 98.2 & 98.0 & 92.2 & 57.6 & 52.0 & 92.1 & 66.3 & 67.0 \\
 & mean & 75.1 & 94.7 & 98.3 & 96.7 & 91.2 & 53.4 & 56.3 & 91.8 & 65.4 & 66.7 \\
\midrule
\multirow{4}{*}{W/o region} & 1 & 90.6 & 97.7 & 97.5 & 95.6 & 95.3 & 64.7 & 59.1 & 91.0 & 64.7 & 69.9 \\
 & 2 & 62.9 & 84.9 & 99.6 & 90.3 & 84.4 & 52.2 & 51.2 & 91.8 & 65.4 & 65.1 \\
 & 3 & 81.2 & 86.1 & 97.1 & 90.7 & 88.8 & 65.6 & 45.8 & 87.5 & 61.8 & 65.2 \\
 & mean & 78.2 & 89.6 & 98.1 & 92.2 & 89.5 & 60.8 & 52.0 & 90.1 & 64.0 & 66.7 \\
\midrule
\multirow{4}{*}{Ours} & 1 & 92.4 & 90.8 & 96.1 & 86.3 & 91.4 & 78.6 & 74.8 & 94.3 & 64.0 & 77.9 \\
 & 2 & 84.4 & 95.3 & 97.8 & 85.2 & 90.7 & 77.7 & 80.2 & 95.0 & 63.5 & 79.1 \\
 & 3 & 70.5 & 71.4 & 96.1 & 76.8 & 78.7 & 61.6 & 57.1 & 92.5 & 60.1 & 67.8 \\
 & mean & 82.4 & 85.8 & 96.7 & 82.8 & 86.9 & 72.6 & 70.7 & 93.9 & 62.5 & 74.9 \\
\bottomrule
\end{tabular}}
\end{table}

\vspace{4pt}\noindent\textbf{Seeds.}
\Cref{tab::seeds} lists every seed of the three paper models.
Most ScanNet lie and sit clips start in the posture ($82\%$ and $62\%$), and one seed in three of each model with a height map stands up on them: in the oracle setting, the second seed of the model without the target region ends standing in $15\%$ of the lying clips (other seeds: under $1\%$), and the third seed of ours in $22\%$ of the sitting and $17\%$ of the lying clips (other seeds: under $3\%$).
The scene-agnostic model, which has no height map, varies on lying too ($66.5$ to $82.6\%$); its first seed ends standing in $10\%$ of the lying clips.

\begin{table}[t]\centering\small
\setlength{\tabcolsep}{2.0pt}
\caption{\textbf{Training recipe}, per seed. ScanNet SR (\%) of our model and of the model trained without one part of the recipe, per action at the fixed length, in the oracle (GT end position) and pipeline settings, and the share of the $751$ walks that end seated. Without: the end-pose loss, caption augmentation, last-frame padding, EMA. \emph{Resampled}: our checkpoints evaluated again with the samples of the ablation runs; \emph{raw weights}: the same runs without the EMA average, with the same samples (\cref{tab::abl_model} reports them as without EMA); \emph{retrained}: separate runs trained without EMA.}
\label{tab::recipe}
\resizebox{\columnwidth}{!}{%
\begin{tabular}{llccccc@{\hskip 6pt}ccccc@{\hskip 6pt}cc}
\toprule
 & & \multicolumn{5}{c}{Oracle} & \multicolumn{5}{c}{Pipeline} & \multicolumn{2}{c}{Seated walks} \\
\cmidrule(lr){3-7}\cmidrule(lr){8-12}\cmidrule(lr){13-14}
Model & Seed & Lie & Sit & Up & Walk & Avg. & Lie & Sit & Up & Walk & Avg. & Orc. & Pip. \\
\midrule
\multirow{3}{*}{Ours} & 1 & 92.4 & 90.8 & 96.1 & 86.3 & 91.4 & 78.6 & 74.8 & 94.3 & 64.0 & 77.9 & 0.9 & 0.5 \\
 & 2 & 84.4 & 95.3 & 97.8 & 85.2 & 90.7 & 77.7 & 80.2 & 95.0 & 63.5 & 79.1 & 0.9 & 0.5 \\
 & 3 & 70.5 & 71.4 & 96.1 & 76.8 & 78.7 & 61.6 & 57.1 & 92.5 & 60.1 & 67.8 & 4.9 & 4.4 \\
\midrule
\multirow{3}{*}{Ours, resampled} & 1 & 92.9 & 92.3 & 92.8 & 86.3 & 91.1 & 77.2 & 75.3 & 92.1 & 63.2 & 77.0 & 0.5 & 0.5 \\
 & 2 & 87.9 & 95.9 & 95.0 & 85.6 & 91.1 & 77.2 & 81.0 & 92.8 & 64.7 & 79.0 & 0.3 & 0.3 \\
 & 3 & 71.4 & 71.2 & 95.7 & 77.0 & 78.8 & 58.5 & 56.5 & 92.5 & 61.0 & 67.1 & 3.9 & 3.5 \\
\midrule
\multirow{3}{*}{Ours, raw weights} & 1 & 93.3 & 91.5 & 92.8 & 86.4 & 91.0 & 78.1 & 75.3 & 92.1 & 63.2 & 77.2 & 0.5 & 0.7 \\
 & 2 & 87.5 & 95.7 & 95.0 & 85.5 & 90.9 & 79.0 & 81.7 & 92.8 & 64.7 & 79.6 & 0.3 & 0.3 \\
 & 3 & 71.9 & 71.9 & 96.1 & 76.8 & 79.2 & 58.0 & 57.1 & 92.5 & 60.5 & 67.0 & 3.7 & 3.9 \\
\midrule
\multirow{2}{*}{W/o end-pose loss} & 1 & 72.8 & 75.9 & 92.8 & 71.4 & 78.2 & 61.2 & 59.7 & 90.7 & 53.9 & 66.4 & 10.4 & 10.5 \\
 & 2 & 90.2 & 80.6 & 95.3 & 75.1 & 85.3 & 74.1 & 68.4 & 91.4 & 57.9 & 73.0 & 7.1 & 8.5 \\
\midrule
\multirow{2}{*}{W/o caption aug.} & 1 & 79.9 & 81.4 & 94.6 & 84.4 & 85.1 & 64.7 & 62.7 & 91.0 & 64.2 & 70.7 & 1.2 & 1.2 \\
 & 2 & 84.8 & 85.7 & 84.2 & 82.4 & 84.3 & 69.2 & 69.5 & 84.9 & 62.7 & 71.6 & 3.2 & 2.1 \\
\midrule
\multirow{2}{*}{W/o padding} & 1 & 88.8 & 77.4 & 93.9 & 83.6 & 85.9 & 75.4 & 63.1 & 92.5 & 63.5 & 73.6 & 2.0 & 2.1 \\
 & 2 & 86.6 & 90.6 & 92.5 & 87.7 & 89.4 & 74.1 & 74.2 & 90.3 & 65.0 & 75.9 & 2.0 & 1.1 \\
\midrule
\multirow{3}{*}{W/o EMA, retrained} & 1 & 84.4 & 94.2 & 93.5 & 83.5 & 88.9 & 71.9 & 81.4 & 95.3 & 63.8 & 78.1 & 0.1 & 0.5 \\
 & 2 & 94.6 & 93.6 & 93.9 & 83.9 & 91.5 & 86.6 & 80.8 & 93.2 & 64.3 & 81.2 & 2.0 & 1.3 \\
 & 3 & 85.3 & 94.5 & 86.4 & 80.0 & 86.5 & 68.8 & 79.7 & 87.8 & 61.4 & 74.4 & 1.5 & 1.5 \\
\bottomrule
\end{tabular}}
\end{table}

\vspace{4pt}\noindent\textbf{Training recipe.}
\Cref{tab::recipe} breaks the recipe ablation of \cref{tab::abl_model} down by seed and action.
Without the end-pose loss, $7$ to $11\%$ of the walks end seated in both seeds and both settings, against under $1\%$ in two of our seeds and under $5\%$ in the third, and the walking SR lies below every seed of ours in both settings.
EMA has no effect: it only averages the saved weights, and the raw weights of our runs, evaluated with the same samples, differ from the averaged ones by at most $0.6$ points in mean SR and $1.8$ points per action.
The other per-action differences lie within what separate samples and runs produce: evaluated again with other samples, our checkpoints move by up to $3.5$ points per action, and the third run retrained without EMA reaches only $86.4\%$ on standing up in the oracle setting, although EMA has no effect; the drop of standing up without caption augmentation ($84.2\%$) also occurs in one of its two seeds only.

\section{Comparison Protocols}
\label{sec::supp_protocols}

\noindent\textbf{Afford-Motion.}
We run the released HUMANISE checkpoints of Afford-Motion~\cite{wang2024affordmotion}, the affordance stage (CDM-Perceiver, $200$k steps) and the motion stage (CMDM-Enc, $400$k steps), each with $500$ diffusion steps, on the $279$ clips of our ScanNet set that lie in the official HUMANISE test scenes, and map its $22$ joints into our canonical frame.
Its networks read points, not the mesh: its released preprocessing keeps the vertices and vertex colors of the ScanNet mesh and drops the faces, and each clip receives $8{,}192$ of these points, sampled in a $4\times4$\,m square placed around its motion.
From the same view (\cref{tab::sameview}), the view's colored points are cropped and sampled in the same way (its $4{,}096$ points repeated to $8{,}192$, as its own sampling does when a square holds fewer), so the format, the point count and the crop are unchanged and only the coverage differs: the surfaces one camera sees instead of the whole scan.
Its SR is computed with the joint-based evaluation (\cref{sec::supp_eval}), as are Cen et al.\ and, for \cref{tab::afford}, our model, whose joints we save in a re-run of the same seeds; on these samples the joint-based and the SMPL-X-based evaluation give our model $74.4\%$ and $74.7\%$, while for our scene-agnostic model the joint-based one is more lenient ($89.0\%$ against $85.5\%$).
Its physical metrics are computed with our code after resampling its joints from $30$ to $16$\,fps.
For FID and R-precision, the reference is the HUMANISE GT motion temporally resampled to our clip length ($97$ frames, $49$ for standing up), and each clip of a baseline, which has the GT length, is resampled from its own length to that of its reference clip, the same warp as the reference.
Its time per clip is read from its evaluation logs: $211.6$\,s and $95.4$\,s per batch of $32$ clips for the two stages on an RTX PRO 5000, that is $9.6$\,s per clip; its released code recomputes its frozen encoders at every diffusion step, and computing them once per batch gives identical output at $0.65$\,s per clip.

\vspace{4pt}\noindent\textbf{Cen et al.}
We score the released test results of Cen et al.~\cite{cen2024text_scene}: the two-stage model, with the target located by ChatGPT among the ground-truth ScanNet boxes, ten samples per clip.
Each of our $279$ clips is matched to its sample by scene, action, object, sentence and scene translation, and the placement by the ground-truth root trajectory, which the released ground truth reproduces to within $10^{-6}$\,m after one translation per sample.
Its SMPL-X parameters are decoded with the neutral body, as by its authors, and mapped into our canonical frame like Afford-Motion's joints; the released ground truth sent through the same chain scores $94.4\%$, the ceiling set by the postures of the ground truth itself.
FID, R-precision and the physical metrics are computed as for Afford-Motion; we report the mean over the ten samples (mean SR $74.9\pm1.5\%$).
Its released code takes $1.1$\,s per clip on an idle RTX PRO 5000 (both stages, one motion, batch $1$).
From the view, we run its released code and HUMANISE weights unchanged and only build its input: the view's $4{,}096$ points repeated to the $32{,}768$ it expects (its scene sensors read the nearest point, so repetition changes nothing), normals from a PCA over $16$ neighbors oriented to the camera, the annotated object restricted to the view (the view points within $5$\,cm of its scan vertices) in place of ChatGPT's choice among all boxes, a floor plane (an $8$\,m square around the target, sampled every $10$\,cm) wherever no view point lies within $0.15$\,m, and its default lengths ($2$\,s for standing up, $4$\,s otherwise).
It then reaches $67.5\%$ (\cref{tab::sameview}), $57.9\%$ without the floor plane, and $43.7\%$ with our grounder's region instead of the annotated object ($30.3\%$ without the floor plane).

\vspace{4pt}\noindent\textbf{LINGO.}
LINGO~\cite{jiang2024lingo} receives a $2$\,cm occupancy grid of the view's cloud, each occupied column filled down to the floor as in its own scenes, the observed first frame as its initial pose, and our grounder's point (or the GT end position) as the pelvis goal; HUMANISE's sentences are mapped to its phrases (walk, sit down on, lie down on, stand up from).
LINGO is an autoregressive diffusion model: each $16$-frame window is conditioned on a CLIP encoding of the current phrase, the occupancy around the body, the pelvis goal and the two previous frames; walking follows a path that A$^*$ plans on the occupancy grid, a timing model decides when to pass to the next phrase, and an MLP and a $100$-step fit turn its joints into SMPL-X.
The view's points fill its $2$\,cm test grid ($8\times2\times12$\,m) in its own frame: the floor layer is occupied, and each column holding a point $0.05$ to $2.0$\,m above the floor is widened by two cells and filled from the floor to its highest point ($77\%$ of the furniture columns of its own grids are filled from the floor).
Its two-frame prefix is the observed first frame, so it starts in the observed pose; a walking goal is moved to the nearest free cell of its A$^*$ map, sitting and lying start with ``walk'' when the goal is at least $1$\,m away, and standing up gets no goal, which its code masks.
Its SMPL-X output (male, zero shape) is scored from $22$ joints with the joint-based rule; with the GT end position as goal it reaches $74.4\%$ on the $279$ clips (lie $19.1\%$, sit and stand up $100\%$, walk $78.6\%$).
Its own sampler, path planner and SMPL-X fit run unchanged; it never produces lying, also in its own demonstration scene.
Its motions have their own length, so FID and the physical metrics use them at their own length, resampled from $30$ to $16$\,fps, as ours; its released code takes $2.2$\,s per clip on an idle RTX PRO 5000.

\vspace{4pt}\noindent\textbf{Kimodo.}
Kimodo~\cite{rempe2026kimodo} (Kimodo-SMPLX-RP-v1, released code and defaults: $100$ DDIM steps, default guidance, post-processing on) receives ``A person'' followed by the instruction in the third person, the observed first frame as a full-body keyframe at frame $0$, and our grounder's point (or the GT end position) as a 2D root waypoint at the last frame, for the GT length at $30$\,fps; it takes no scene, and we draw one sample per clip.
Through the same conversion, the GT motions score $94.4\%$ on the $279$ clips, as the recordings, and every generated motion starts at the observed pelvis.
It ends $56\%$ of the ScanNet walks seated, with the pelvis at a median height of $0.65$\,m and the feet on the floor, at the grounder's point, which lies on the object; its released code takes $2.0$\,s per clip.
Kimodo reaches $57.3\%$ on these clips without any scene input (\cref{tab::afford}) because the success rule tests where the body ends and in which posture, not its contact with the furniture: the keyframe gives it the observed start, the waypoint our grounder's target and the sentence the end posture.
All $47$ lie clips start lying on the target, and it ends lying in place in $74.5\%$ of them; it stands up from the seated start in $88.2\%$, but it walks onto the object on which the waypoint lies (walk $20.0\%$); with the GT end position as waypoint it reaches $84.8\%$.
The missing scene shows in the physical metrics, the highest of \cref{tab::afford} (penetration $0.639$, collision $0.582$), and in HM3D houses, where it reaches $25.0\%$ and completes no walk.

\begin{table}[t]\centering\small
\setlength{\tabcolsep}{2.6pt}
\caption{\textbf{Baselines from the same view} on the $279$ ScanNet clips of the official HUMANISE test scenes, SR per action and its mean (\%), same evaluation protocol. \emph{Target}: what tells the model where to act; \emph{GT object}: the HUMANISE target object's points in the view.}
\label{tab::sameview}
\resizebox{\columnwidth}{!}{%
\begin{tabular}{lllccccc}
\toprule
Method & Scene & Target & Lie & Sit & Stand up & Walk & Avg. \\
\midrule
Afford-Motion & mesh & crop around GT motion & 95.7 & 58.6 & 67.6 & 57.1 & 69.8 \\
 & view & crop, its wording & 91.5 & 58.6 & 76.5 & 41.4 & 67.0 \\
 & view & crop, our sentences & 76.6 & 48.3 & 67.6 & 40.0 & 58.1 \\
Cen et al. & mesh & boxes and ChatGPT & 78.3 & 67.9 & 64.4 & 88.9 & 74.9 \\
 & view & GT object & 64.5 & 68.4 & 68.6 & 68.6 & 67.5 \\
 & view & our grounder's region & 66.7 & 34.5 & 47.1 & 26.4 & 43.7 \\
LINGO & view & our grounder's point & 8.5 & 46.6 & 100.0 & 48.6 & 50.9 \\
 & view & GT end position & 19.1 & 100.0 & 100.0 & 78.6 & 74.4 \\
Kimodo & none & our grounder's point & 74.5 & 46.6 & 88.2 & 20.0 & 57.3 \\
 & none & GT end position & 95.7 & 100.0 & 97.1 & 46.4 & 84.8 \\
Ours & view & our grounder & 74.5 & 69.5 & 98.0 & 55.5 & 74.4 \\
 & view & GT end position & 80.1 & 89.1 & 100.0 & 74.0 & 85.8 \\
\bottomrule
\end{tabular}}
\end{table}

\begin{table}[t]\centering\small
\setlength{\tabcolsep}{3.2pt}
\caption{\textbf{External methods outside ScanNet}, mean SR (\%) in our held-out rooms and HM3D houses from the view, by the criteria of \cref{sec::supp_eval} applied to joints; \emph{Posture}: share of held-out clips ending in the posture of the action; \emph{Object}: held-out clips with a detected target object, judged by the distance to it (ScanNet criterion), which does not depend on the initial pose. Ours: three seeds (two in HM3D houses, trained without HM3D clips).}
\label{tab::rooms}
\resizebox{\columnwidth}{!}{%
\begin{tabular}{llcccc}
\toprule
Method & Target & Held-out & HM3D & Posture & Object \\
\midrule
\multicolumn{6}{l}{\textit{Oracle (GT target)}} \\
Afford-Motion & crop around GT motion & 11.7 & 3.8 & 54.5 & 37.3 \\
Cen et al. & GT target object & 6.6 & 12.9 & 41.1 & 41.9 \\
LINGO & GT end position & 59.8 & 92.2 & 74.8 & 48.3 \\
Kimodo & GT end position & 76.0 & 48.1 & 76.0 & 65.8 \\
Ours & GT end, region & 78.3 & 83.5 & 93.2 & 67.5 \\
Ours w/o region & GT end position & 89.6 & 96.2 & 92.3 & 67.7 \\
\midrule
\multicolumn{6}{l}{\textit{Pipeline (our grounder's target)}} \\
Cen et al. & region & 2.9 & 4.5 & 30.8 & -- \\
LINGO & point & 45.2 & 45.1 & 73.2 & 44.1 \\
Kimodo & point & 55.3 & 25.0 & 75.7 & 62.8 \\
Ours & point and region & 60.8 & 39.5 & 90.6 & 64.1 \\
\bottomrule
\end{tabular}}
\end{table}

\vspace{4pt}\noindent\textbf{The same view.}
\Cref{tab::sameview} runs the baselines from the single view our model sees.
Afford-Motion gets the $4$\,m crop of the view's colored cloud around the GT motion, as in its protocol, Cen et al.\ the view's cloud with normals and a floor plane where the view shows none (without it, its bodies end below the floor), and LINGO as above.
On their published inputs our adapters reproduce the published setting ($74.0\%$ for Afford-Motion, $69.8\%$ with its own test script; $74.6\%$ for Cen et al., $74.9\%$ released).
From the view, every baseline falls below ours, even when given the GT target object or the GT end position.

\vspace{4pt}\noindent\textbf{Outside ScanNet.}
In our held-out rooms and HM3D houses (\cref{tab::rooms}), the rule for rooms without object labels (\cref{sec::supp_eval}) is applied to joints: the end root height, the pelvis joint plus the clip's constant root offset, and the torso direction give the posture, and the final pelvis must lie within $0.5$\,m of the GT end position.
On identical samples of our model this agrees with the SMPL-X-based evaluation on $96.8$ to $98.6\%$ of the clips and within two points of mean SR.
With one sample per seed, it gives our model $60.8$ and $39.5\%$ (\cref{tab::afford,tab::rooms}), against $59.8$ and $41.7\%$ in \cref{tab::main} with the SMPL-X-based evaluation and three samples per seed.
Afford-Motion and Cen et al.\ do not take the initial pose, so their motions start $1$ to $2$\,m from the person; the posture and the distance to the GT target object do not depend on the initial pose, and both keep them far behind.
Cen et al.\ is given the target object detected by the engine (on $281$ held-out and $33$ HM3D clips) and our grounder's region elsewhere (stand-up clips, floor actions and actions without a target object).
LINGO, which uses scene geometry and gets a goal, transfers on walking and sitting: with the GT end position it comes within four points of our model without the target region in HM3D houses ($92.2$ against $96.2\%$), where only these two actions are scored, but it never produces lying and rarely completes the floor actions of our rooms.
With the GT end position, our model reaches the posture of the action in $93\%$ of the held-out clips, but its final position lies a median $0.28$\,m from the GT one, so it passes the $0.5$\,m criterion less often than the model without the region ($78.3$ against $89.6\%$; $92\%$ with a $1$\,m radius): the jitter of the training point trades end precision for pipeline SR (\cref{tab::abl_model}).

\vspace{4pt}\noindent\textbf{HUMANISE-trained model.}
The $1{,}571$ HUMANISE training clips that we rendered as views without the person lie in $89$ ScanNet scans, none of which is one of the $63$ test scans; $32$ further clips serve as validation.
The model is trained on them with the recipe and the number of steps of our own models, so the only difference is the data.
The size-matched set of ours is $1{,}571$ full clips drawn at random from our training list, without static clips.
Every HUMANISE clip is temporally resampled to our $16$\,fps at the fixed length of its action ($97$ frames, $49$ for standing up); ours have $49$ to $129$ frames.
The HUMANISE-trained model is therefore tied to these lengths: at the predicted length its ScanNet SR falls to $77.7\%$, walking to $51.2\%$, while ours keeps $87.1\%$ (scene-agnostic models, oracle setting).

\vspace{4pt}\noindent\textbf{HM3D and held-out rooms.}
Our HM3D numbers use motion models trained without any HM3D clip (the $412$ HM3D clips of the split removed; two seeds per model) and a grounder trained without the $8$ test houses: the training split holds $44$ clips of these houses with other instructions, partly on the same renders, and the grounder's mask renders include their test renders.
Trained with them, the three models of \cref{tab::main} reach $49.5$, $45.8$ and $45.5\%$ in HM3D houses, against $43.5$, $44.0$ and $41.7\%$ without them.
Held-out SR is computed on the $724$ test clips of the fixed split and averaged over the action classes with at least $20$ clips: on the floor, rise from the floor, lie on, sit on, stand up and walk to.
Both sets are small: HM3D has $71$ clips, $51$ of them in the two actions that enter the mean SR, so one sample per seed moves the mean SR of our model by up to $14$ points there and by up to $5$ in the held-out rooms.
\Cref{tab::main} therefore reports both sets as the mean over three seeds with three samples each (HM3D: two seeds).
Fed with the grounder's region, as on ScanNet, our model gains nothing in the held-out rooms over an empty region channel ($-0.5\pm2.3$), and it stays below the model without the target region in both sets.

\begin{table}[t]\centering\small
\setlength{\tabcolsep}{4pt}
\caption{\textbf{ScanNet with the view's depth estimated by VGGT-$\Omega$}: pipeline SR (\%) per action at the fixed length, mean over three seeds ($\pm$ standard deviation of the mean SR).}
\label{tab::omega}
\begin{tabular}{lccccc}
\toprule
Model & Lie & Sit & Stand up & Walk & Avg. \\
\midrule
W/o scene & \cellcolor{second}40.3 & \cellcolor{second}51.7 & \cellcolor{second}84.2 & 46.6 & \cellcolor{second}55.7\pmstd{1.3} \\
W/o region & 39.6 & 48.2 & 83.3 & \cellcolor{second}47.2 & 54.6\pmstd{2.6} \\
Ours & \cellcolor{best}\textbf{62.1} & \cellcolor{best}\textbf{69.9} & \cellcolor{best}\textbf{90.8} & \cellcolor{best}\textbf{48.7} & \cellcolor{best}\textbf{67.9}\pmstd{6.0} \\
\bottomrule
\end{tabular}
\end{table}

\vspace{4pt}\noindent\textbf{ScanNet without the scan's depth.}
VGGT-$\Omega$ runs on the single RGB view without the person at $512$ pixels.
Each of the $4{,}096$ points of the view keeps its pixel, and with it its color and DINOv2 feature, and receives the estimated depth.
VGGT-$\Omega$'s depth is not metric, so we scale it so that a $0.3$\,m disc of floor under the initial pelvis lies at the depth that the initial pose gives it, as the engine anchors its clouds on the body; the true intrinsics and camera pose are kept.
The median relative depth error is $10\%$, and the anchor makes the room $7.5\%$ larger than the true scale in the median clip and more than $29\%$ larger in a quarter of the clips.
The grounder and the motion models are run on these clouds without any change; \cref{tab::omega} gives the SR per action, and in the oracle setting our model reaches $84.2\%$.

\section{Inference Time}
\label{sec::supp_time}

\Cref{tab::time} times every stage of our pipeline for one clip, from the photograph without the person to SMPL-X joints, warm and with batch size one; reading the image from disk is excluded. Classifier-free guidance doubles the transformer's work per step, so sampling dominates at $16$ steps and VGGT-$\Omega$ at $2$.

\begin{table}[h]\centering\small
\setlength{\tabcolsep}{3pt}
\caption{\textbf{Inference time} of our pipeline per clip (ms, median of $30$ runs, RTX PRO 5000).}
\label{tab::time}
\begin{tabular}{lccc}
\toprule
Stage & $16$ steps & $4$ steps & $2$ steps \\
\midrule
VGGT-$\Omega$ depth of the view & 37.7 & 37.7 & 37.7 \\
cloud, normals, DINOv2-S features & 10.5 & 10.5 & 10.5 \\
grounder & 5.4 & 5.1 & 5.1 \\
motion model with its inputs & 67.2 & 27.2 & 20.4 \\
SMPL-X joints & 0.8 & 0.8 & 0.8 \\
\midrule
total & 121.5 & 81.4 & 74.5 \\
\bottomrule
\end{tabular}
\end{table}

\section{Grounder}
\label{sec::supp_grounder}

\begin{table}[h]\centering\small
\setlength{\tabcolsep}{4pt}
\caption{\textbf{Grounder on ScanNet}: median end-point error, share within $0.5$ and $1$\,m, and mask IoU.}
\label{tab::grounder}
\begin{tabular}{lcccc}
\toprule
Action & median (m) & $<0.5$\,m & $<1$\,m & IoU \\
\midrule
Sit & 0.46 & 53\% & 82\% & 0.34 \\
Stand up & 0.70 & 22\% & 88\% & 0.41 \\
Walk & 0.82 & 25\% & 64\% & 0.27 \\
\bottomrule
\end{tabular}
\end{table}

The grounder embeds every point, lets $256$ seed points with $16$ neighbors each attend to the sentence, predicts a per-point target logit, and returns the soft-mask centroid with a regressed end point.
\cref{tab::grounder} gives its accuracy on ScanNet.
Renders with target-mask labels from $600$ ScanNet scans disjoint from the evaluation raised the object-relative accuracy of walk targets from $47\%$ to $66\%$ and of doors from $13\%$ to $59\%$, while renders of other houses, textured or vertex-colored, never did; the pretraining data must match the benchmark's distribution of initial poses and stay in the final training mix.

\section{Training Details}
\label{sec::supp_train}

\noindent\textbf{Losses.}
Clips are normalized per channel by the mean and standard deviation of $512$ training clips.
With $\tau\sim\mathcal{U}(0,1)$, Gaussian noise $\bm{\epsilon}$ whose first frame is set to $\bm{X}_0$ (the inpainting of the main paper) and $\bm{X}_\tau=(1-\tau)\bm{\epsilon}+\tau\bm{X}$, the motion model predicts the velocity $\bm{v}$ and minimizes
\begin{equation}
\mathcal{L}=\mathcal{L}_\text{flow}+\mathcal{L}_\text{end}+\mathcal{L}_\text{pose},
\end{equation}
where $\mathcal{L}_\text{flow}$ is the mean squared error between $\bm{v}$ and $\bm{X}-\bm{\epsilon}$ over all channels and frames of each clip (the padding of shorter clips in a batch is masked out).
The two auxiliary losses act on the predicted clean motion $\hat{\bm{X}}=\bm{X}_\tau+(1-\tau)\bm{v}$ in metric units and weight each clip $b$ of a batch by its $\tau_b$, so that estimates close to the data count most.
With $\hat{\bm{u}}_{b,t}$ the planar root velocity of frame $t$ and $\bm{p}_b$ the GT end position,
\begin{equation}
\mathcal{L}_\text{end}=\frac{\sum_{b}\tau_b\,\lVert\sum_{t}\hat{\bm{u}}_{b,t}-\bm{p}_b\rVert^2}{\sum_{b}\tau_b},
\end{equation}
so the integrated root path must end at the target.
$\mathcal{L}_\text{pose}$ applies hinge penalties, weighted by $\tau_b$ in the same way, that push the last four frames into the posture class of the clip's action (standing after walking or standing up, seated, lying, or on the floor), with the thresholds on the root height $r$ and the torso alignment $u$ of the posture classes in \cref{sec::supp_eval}; static clips use the class of their action.

\vspace{4pt}\noindent\textbf{Dropout and augmentation.}
Per sample, the sentence is replaced by a learned null token with probability $0.1$, which enables classifier-free guidance at inference (guidance scale $1.5$), and the scene tokens are dropped with probability $0.3$, leaving learned null tokens.
For our model, the target point is jittered by $\mathcal{N}(0,0.3^2)$\,m on half of the samples.
Last-frame padding appends to a clip shorter than $120$ frames, with probability $0.5$, $8$ to $56$ frames that repeat its final pose with zero planar root velocity and Gaussian noise of standard deviation $0.002$ on the rotations, up to $128$ frames; the end position and the caption are kept.
Caption augmentation replaces the caption of a static clip, with probability $0.5$, by a goal-state caption (``sit on the sofa'' for a person who remains seated).

\vspace{4pt}\noindent\textbf{Optimization.}
Every motion model is trained from scratch with AdamW (learning rate $3{\times}10^{-4}$, weight decay $10^{-4}$, no warm-up), a cosine decay to zero over $12{,}000$ steps, batch size $64$ and gradient clipping at norm $1$.
Our model and the model without the target region keep an exponential moving average of the weights (decay $0.999$), which is the model we evaluate.
We evaluate the weights after the last step, without checkpoint selection.

\vspace{4pt}\noindent\textbf{Ablated models.}
The scene-agnostic model (\emph{w/o scene}) has no scene tokens and is trained without sentence dropout, caption augmentation or weight averaging, so it is sampled without guidance.
The model without the target region uses our recipe without the region channel and the jitter.
\Cref{tab::capture} trains both recipes on HUMANISE and on $1{,}571$ of our clips, and each row of \cref{tab::abl_model} changes one component.

\vspace{4pt}\noindent\textbf{Length predictor.}
The length predictor $d$ is an MLP with two hidden layers of width $256$ (GELU, dropout $0.1$) on standardized inputs: the mean of the sentence's text tokens, taken from the frozen text encoder (T5 and its learned projection) of a trained scene-agnostic model, and the target distance $\lVert\hat{\bm{p}}\rVert$.
It regresses $\log T$ on the $4{,}262$ full training clips with a Huber loss ($\delta=0.5$), AdamW (learning rate $10^{-3}$, weight decay $10^{-2}$), a cosine decay and batch size $256$.

\vspace{4pt}\noindent\textbf{Grounder.}
The grounder minimizes $\mathcal{L}^{g}_\text{end}+0.5\,\mathcal{L}_\text{mask}+0.5\,\mathcal{L}_\text{cen}$: a smooth-$L_1$ loss on the regressed end point, a binary cross-entropy on the per-point target logits with positive points up-weighted, and a smooth-$L_1$ loss between the soft-mask centroid and the centroid of the target mask.
Initialized from an earlier grounder checkpoint, it is trained for $8{,}000$ steps on the end points of the corpus training clips and the $72{,}383$ rendered views, with AdamW (weight decay $10^{-2}$), a cosine decay and gradient clipping at norm $1$.

\section{Layout-Specific Data}
\label{sec::supp_layout}

We held out $21$ obstacle and around-the-table rooms and $3$ television rooms as test rooms and trained the model without the target region with and without their layout's data (two seeds each).
All $125$ obstacle clips cut collisions in the held-out obstacle rooms by $15\%$ and penetration by $14\%$; half of them did nothing.
Eighteen clips of the television layout cut collisions in held-out television rooms by $62\%$ and penetration by $50\%$, and improved the other obstacle rooms too.
Neither transferred to ScanNet, where collisions stayed equal and the SR was equal or lower.
Layout data improve in-domain plausibility, not the SR in real rooms.

\end{document}